\pdfoutput=1
\documentclass[11pt,a4paper]{article}

\usepackage[T1]{fontenc}
\usepackage[utf8]{inputenc}
\usepackage{lmodern}
\usepackage[margin=2.4cm]{geometry}
\usepackage{amsmath,amssymb}
\usepackage{booktabs,tabularx,array,longtable}
\usepackage{graphicx}
\usepackage{rotating}
\usepackage{xcolor}
\usepackage{tikz}
\usetikzlibrary{arrows.meta,positioning,fit,backgrounds,shapes.geometric,shapes.multipart,shapes.symbols,calc,shadows}
\usepackage{listings}
\usepackage{enumitem}
\usepackage{float}
\usepackage{caption}
\usepackage[export]{adjustbox}
\usepackage{subcaption}
\usepackage[numbers,sort&compress]{natbib}
\usepackage{hyperref}
\hypersetup{colorlinks=true,linkcolor=blue,citecolor=blue,urlcolor=blue,filecolor=blue}
\usepackage{xurl}

\setlist{itemsep=1pt,topsep=3pt}

\definecolor{ink}{HTML}{1F2937}
\definecolor{brand}{HTML}{1D4ED8}
\definecolor{brandlight}{HTML}{DBEAFE}
\definecolor{teal}{HTML}{0F766E}
\definecolor{teallight}{HTML}{CCFBF1}
\definecolor{amber}{HTML}{B45309}
\definecolor{amberlight}{HTML}{FEF3C7}
\definecolor{rose}{HTML}{BE123C}
\definecolor{roselight}{HTML}{FFE4E6}
\definecolor{violet}{HTML}{6D28D9}
\definecolor{violetlight}{HTML}{EDE9FE}
\definecolor{slate}{HTML}{475569}
\definecolor{slatelight}{HTML}{F1F5F9}
\definecolor{green}{HTML}{15803D}
\definecolor{greenlight}{HTML}{DCFCE7}

\tikzset{
  >={Stealth[length=2.4mm]},
  box/.style={draw=#1, fill=#1!12, rounded corners=3pt, align=center, font=\footnotesize, inner sep=4pt, minimum height=8mm, line width=0.6pt},
  box/.default=brand,
  db/.style={cylinder, shape border rotate=90, aspect=0.22, draw=#1, fill=#1!15, align=center, font=\footnotesize, minimum width=22mm, minimum height=12mm, line width=0.6pt},
  db/.default=teal,
  doc/.style={draw=#1, fill=#1!10, align=center, font=\scriptsize, inner sep=3pt, minimum height=7mm, tape, tape bend top=none},
  doc/.default=slate,
  ext/.style={draw=#1, fill=#1!10, dashed, rounded corners=3pt, align=center, font=\footnotesize, inner sep=4pt, minimum height=8mm, line width=0.6pt},
  ext/.default=rose,
  dec/.style={diamond, aspect=2.2, draw=amber, fill=amberlight, align=center, font=\scriptsize, inner sep=1pt},
  arr/.style={->, line width=0.7pt, color=ink!80},
  darr/.style={->, line width=0.7pt, dashed, color=ink!60},
  lbl/.style={font=\scriptsize\itshape, color=slate, fill=white, inner sep=1pt},
  group/.style={draw=#1, rounded corners=6pt, line width=0.8pt, dash pattern=on 4pt off 2pt, inner sep=8pt},
  grouptitle/.style={font=\footnotesize\bfseries, color=#1, fill=white, inner sep=2pt},
}

\newcommand{\nl}{\textsc{NeuroLens}}

\title{\textbf{NeuroLens: An Evidence-Grounded, Self-Updating\\Retrieval-Augmented Generation Workbench\\for Parkinson's Disease Literature}}

\author{
  Harshit Kumar\textsuperscript{1}\quad
  Saptarshi Bej\textsuperscript{1,*}\\[4pt]
  \small \textsuperscript{1}School of Data Science, Indian Institute of Science Education\\
  \small and Research (IISER) Thiruvananthapuram,
  \small Thiruvananthapuram, Kerala 695551, India\\[3pt]
  \small \texttt{harshit22@iisertvm.ac.in}, \texttt{sbej7042@iisertvm.ac.in}\\[3pt]
  \small \textsuperscript{*}Corresponding author: Saptarshi Bej (\href{mailto:sbej7042@iisertvm.ac.in}{\texttt{sbej7042@iisertvm.ac.in}})
}

\date{\small Preprint, December 2026}

\begin{document}
\maketitle

\begin{abstract}
The Parkinson's disease (PD) literature is growing faster than any single researcher can read: PubMed indexes more than 150{,}000 PD publications since 2000, and close to 11{,}000 appeared in 2025 alone. General-purpose large language models (LLMs) can summarise this literature fluently, but they frequently produce claims that cannot be traced to a source. We present \nl{}, an open web workbench that couples a domain-specific retrieval-augmented generation (RAG) pipeline with literature analytics and an evidence-linked paper reader. \nl{} indexes open-access PD full texts from PubMed Central using section- and table-aware chunking, retrieves evidence with a hybrid of dense vectors (\texttt{bge-small-en-v1.5} in Qdrant) and BM25, fuses the two rankings with Reciprocal Rank Fusion, and re-scores candidates with an ONNX cross-encoder before a hosted LLM writes a structured answer in which every claim carries a numbered citation. Each citation resolves to the exact source passage, and one click opens the original paper at that passage, either as a PDF with the match highlighted or as structured section-by-section text. When the retrieved evidence does not support an answer, the system says so instead of generating one. A scheduled job keeps the index current by ingesting newly published PubMed/PMC records daily or weekly and surfaces new arrivals separately. The analytics workspace charts publication trends from 2000 to 2026 for 12 PD sub-fields. We describe the design and report the corpus statistics and a retrieval evaluation on the production models and index. On a 30-question benchmark, the full hybrid pipeline placed an expected paper first for 61\% of the answerable questions and within the top three for 87\% (MRR 0.74), outperforming BM25-only and dense-only retrieval; comparison-style questions remained the hardest. An optional guardrail declined all seven unanswerable questions before generation, at the cost of one false refusal among 23 answerable ones. \nl{} is available at \url{https://neurolens.duckdns.org/}.
\end{abstract}


\section{Introduction}

Parkinson's disease is the fastest-growing neurological disorder worldwide \cite{gbd2018pd,bloem2021pd}, and research on it now spans genetics, protein aggregation, neuroinflammation, glial biology, imaging, digital biomarkers and cell therapy. The literature has grown accordingly. Counting PubMed records year by year (Section~\ref{sec:analytics}), PD publications rose from 1{,}836 in 2000 to 10{,}913 in 2025, for a total of 154{,}192 records between 2000 and 2026. This is consistent with the broader exponential growth of science \cite{bornmann2015growth}. Keyword search engines such as PubMed return ranked lists of papers \cite{lu2011pubmed}, but answering a mechanistic question (for example, \emph{how does $\alpha$-synuclein accumulation in oligodendrocytes contribute to demyelination?}) still means opening and reading dozens of full texts.

Large language models can draft such syntheses quickly, but they are prone to hallucination: fluent statements that are unsupported or wrong \cite{ji2023hallucination}. Even generative search engines that do cite sources often attach citations that do not support the sentence they follow \cite{liu2023verifiability}. Retrieval-augmented generation (RAG) \cite{lewis2020rag} mitigates this by conditioning generation on retrieved documents, and recent work has shown that RAG improves LLM accuracy on medical question answering \cite{xiong2024medrag} and that models can be prompted to cite their evidence \cite{gao2023alce}. In practice, however, a researcher needs more than an answer with bracketed numbers. They need to (i) see the exact passage behind each number, (ii) open the paper at that passage to judge it in context, (iii) know that the index reflects the newest publications, and (iv) understand where a question sits within the field as a whole.

\nl{} is built around these four needs. Its contributions are:
\begin{enumerate}
  \item \textbf{A domain-specific hybrid RAG pipeline for PD} that combines dense and sparse retrieval with Reciprocal Rank Fusion \cite{cormack2009rrf} and cross-encoder reranking, with explicit fallbacks so that a slow or unavailable component degrades quality gracefully rather than failing the request (Section~\ref{sec:rag}).
  \item \textbf{Claim-level traceability}: every citation in an answer maps one-to-one to a retrieved passage, and the reader locates that passage in the original PDF or in a structured full-text view (Section~\ref{sec:reader}).
  \item \textbf{A self-updating corpus}: an incremental, idempotent synchronisation job ingests new PubMed/PMC records on a daily or weekly schedule and reports newly added papers separately (Section~\ref{sec:sync}).
  \item \textbf{Integrated literature analytics} for 12 PD sub-fields from 2000 to 2026, linked to the question-answering workspace (Section~\ref{sec:analytics}).
  \item \textbf{A CPU-only deployment} on a single cloud virtual machine, showing that such a system does not need GPU infrastructure (Section~\ref{sec:impl}), and \textbf{an evaluation} of each retrieval stage and of an optional abstention guardrail on the production models and index (Section~\ref{sec:eval}).
\end{enumerate}

\section{Related work}

\paragraph{Biomedical literature search and question answering.} PubMed and the ecosystem of tools built around it support keyword and concept search over abstracts \cite{lu2011pubmed}. Shared tasks such as BioASQ have driven research on biomedical semantic indexing and question answering for over a decade \cite{tsatsaronis2015bioasq}. Retrievers trained on PubMed search logs, such as MedCPT, improved zero-shot biomedical retrieval \cite{jin2023medcpt}.

\paragraph{Retrieval-augmented generation.} RAG couples a retriever with a generator \cite{lewis2020rag}. Dense passage retrieval \cite{karpukhin2020dpr} and sentence-embedding models \cite{reimers2019sbert,xiao2023bge} provide semantic recall, while lexical models such as BM25 \cite{robertson2009bm25} remain strong for rare exact terms, which are common in biomedicine (gene symbols, variants, assay names). Reciprocal Rank Fusion \cite{cormack2009rrf} merges rankings without calibrating scores, and cross-encoder re-ranking \cite{nogueira2019passage}, often with distilled models such as MiniLM \cite{wang2020minilm} trained on MS~MARCO \cite{bajaj2016msmarco}, raises precision at the top of the list. MedRAG benchmarked RAG configurations for medicine and found consistent gains over LLMs without retrieval \cite{xiong2024medrag}. PaperQA demonstrated an agentic RAG system over full-text scientific papers \cite{lala2023paperqa}.

\paragraph{Citations and evaluation.} ALCE introduced benchmarks and metrics for LLM generation with citations \cite{gao2023alce}. Liu et al.\ audited generative search engines and found that a substantial share of their citations do not fully support the associated statements \cite{liu2023verifiability}. Reference-free RAG evaluation frameworks such as RAGAs \cite{es2024ragas} and the use of strong LLMs as judges \cite{zheng2023judge} make it practical to score faithfulness at scale, with known caveats.

\paragraph{Positioning.} \nl{} does not propose a new retrieval model. It contributes a carefully engineered, disease-focused system that combines well-established components with three features that general tools typically lack: passage-level navigation from a citation into the full text, a continuously updated index with an explicit record of what is new, and field-level analytics in the same interface.

\section{System overview}\label{sec:overview}

\begin{figure}[t]
  \centering
  \begin{subfigure}[t]{0.49\linewidth}\includegraphics[width=\linewidth]{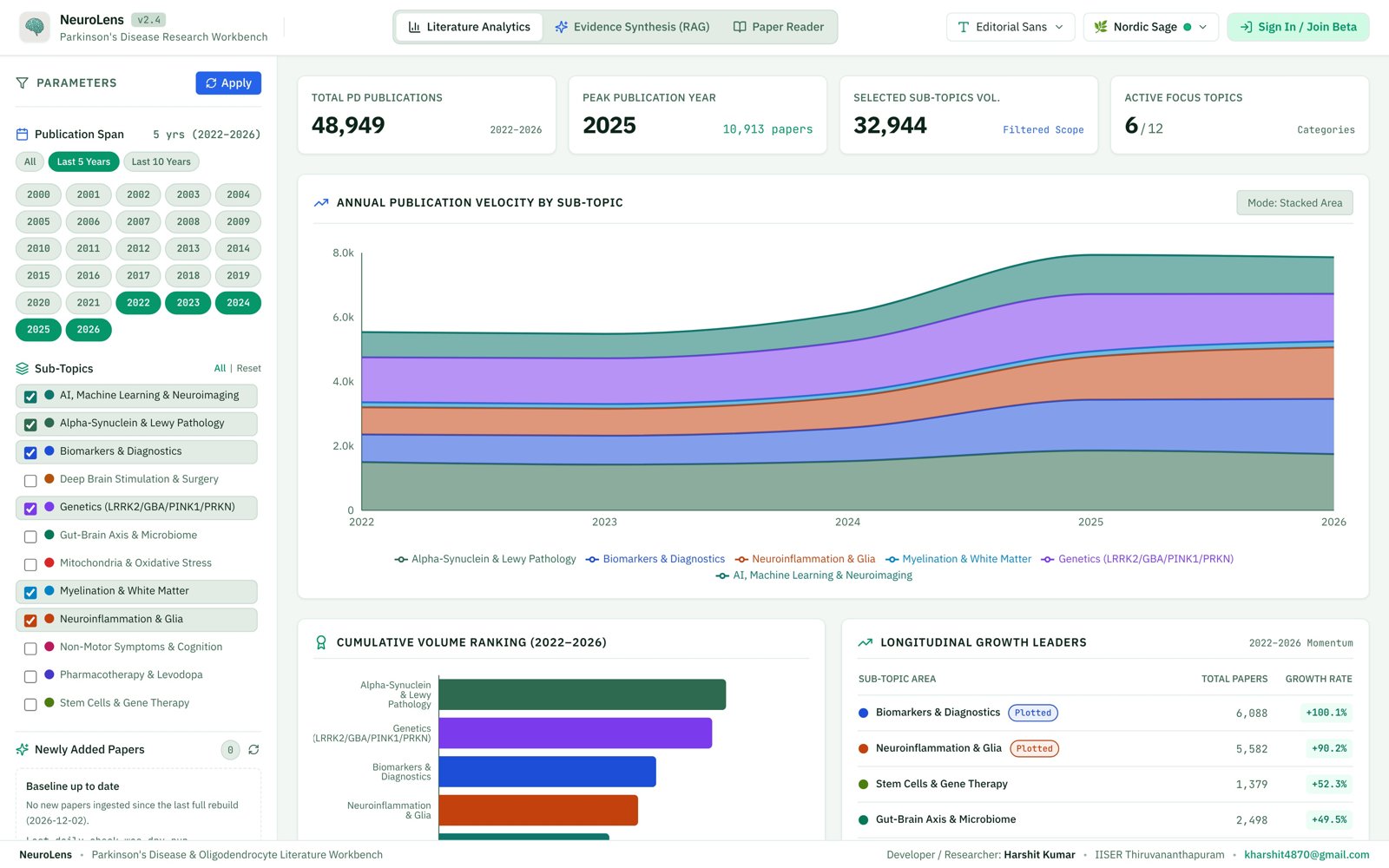}\caption{Literature Analytics.}\end{subfigure}\hfill
  \begin{subfigure}[t]{0.49\linewidth}\includegraphics[width=\linewidth]{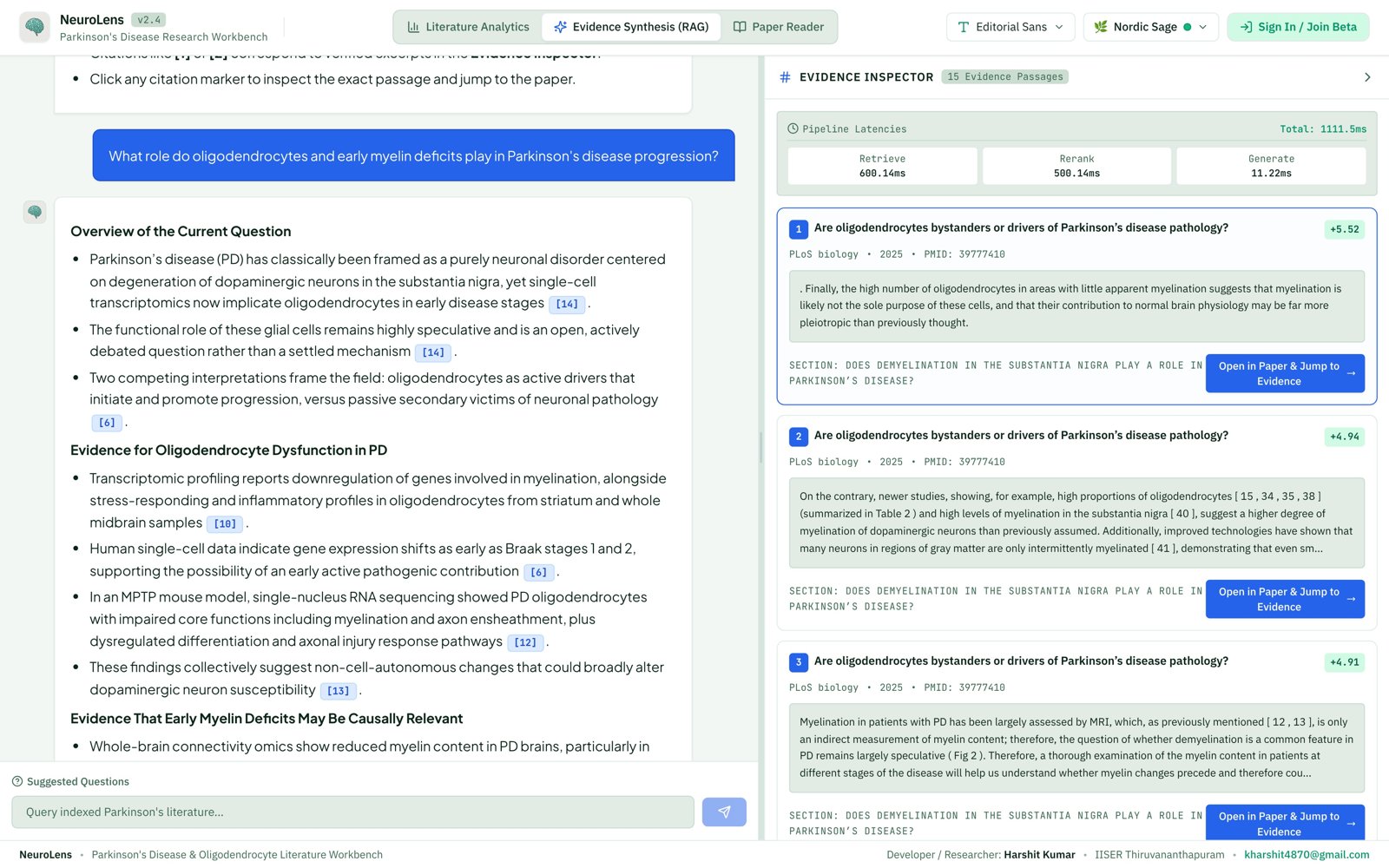}\caption{Evidence Synthesis with Evidence Inspector.}\end{subfigure}\\[4pt]
  \begin{subfigure}[t]{0.49\linewidth}\includegraphics[width=\linewidth]{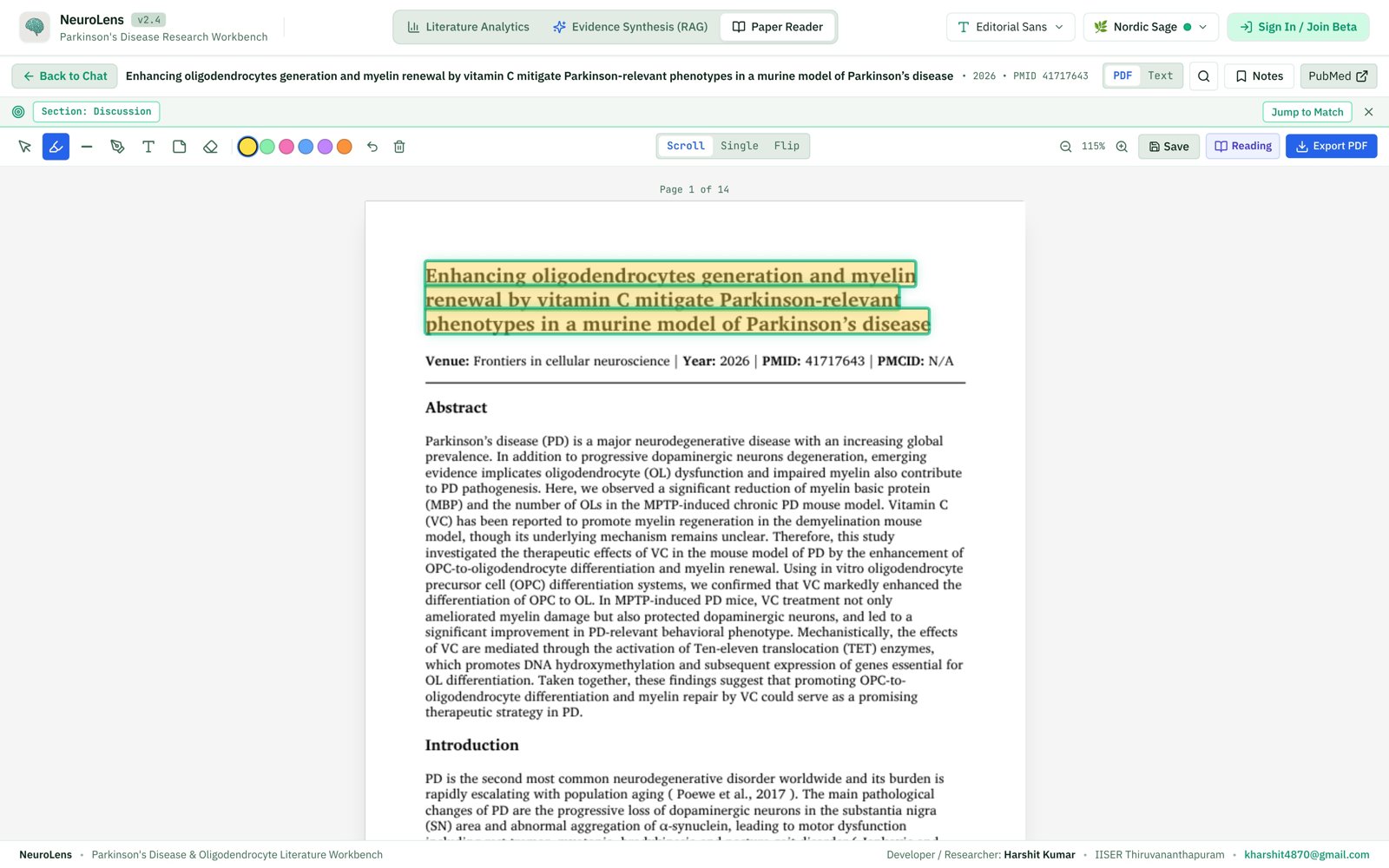}\caption{Reader, PDF view with the cited match highlighted.}\end{subfigure}\hfill
  \begin{subfigure}[t]{0.49\linewidth}\includegraphics[width=\linewidth]{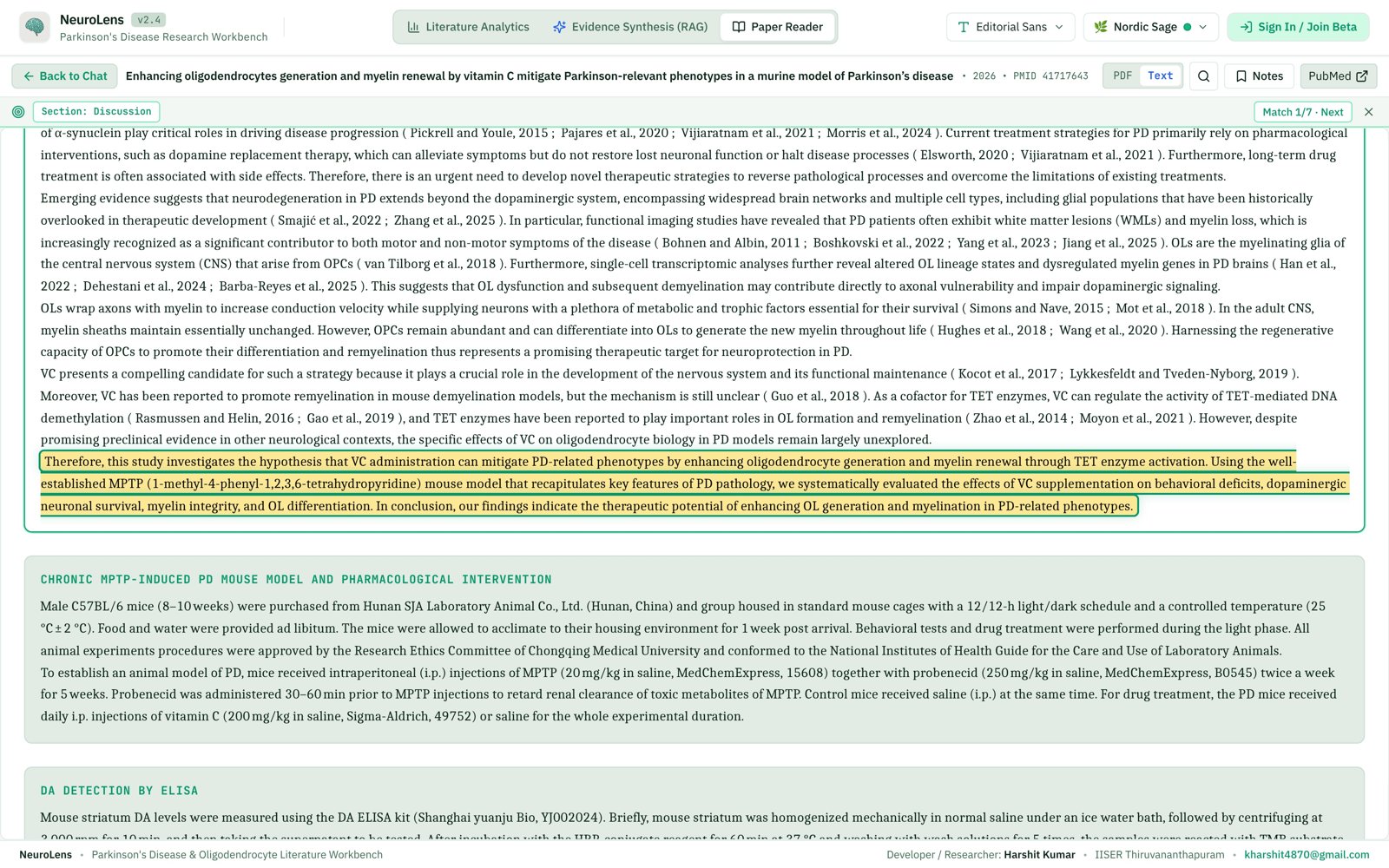}\caption{Reader, structured full-text view.}\end{subfigure}
  \caption{The three workspaces of \nl{}. In (b), each numbered citation in the answer corresponds to a passage card on the right; ``Open in Paper \& Jump to Evidence'' opens (c) or (d) positioned at that passage.}
  \label{fig:ui}
\end{figure}

\nl{} has three user-facing workspaces (Figure~\ref{fig:ui}):
\begin{itemize}
  \item \textbf{Literature Analytics} -- publication trends, growth rankings and newly added papers (Section~\ref{sec:analytics});
  \item \textbf{Evidence Synthesis} -- the RAG assistant with an \emph{Evidence Inspector} panel that lists the ranked source passages (Section~\ref{sec:rag});
  \item \textbf{Paper Reader} -- a catalog plus a PDF and structured-text reader with annotation tools (Section~\ref{sec:reader}).
\end{itemize}

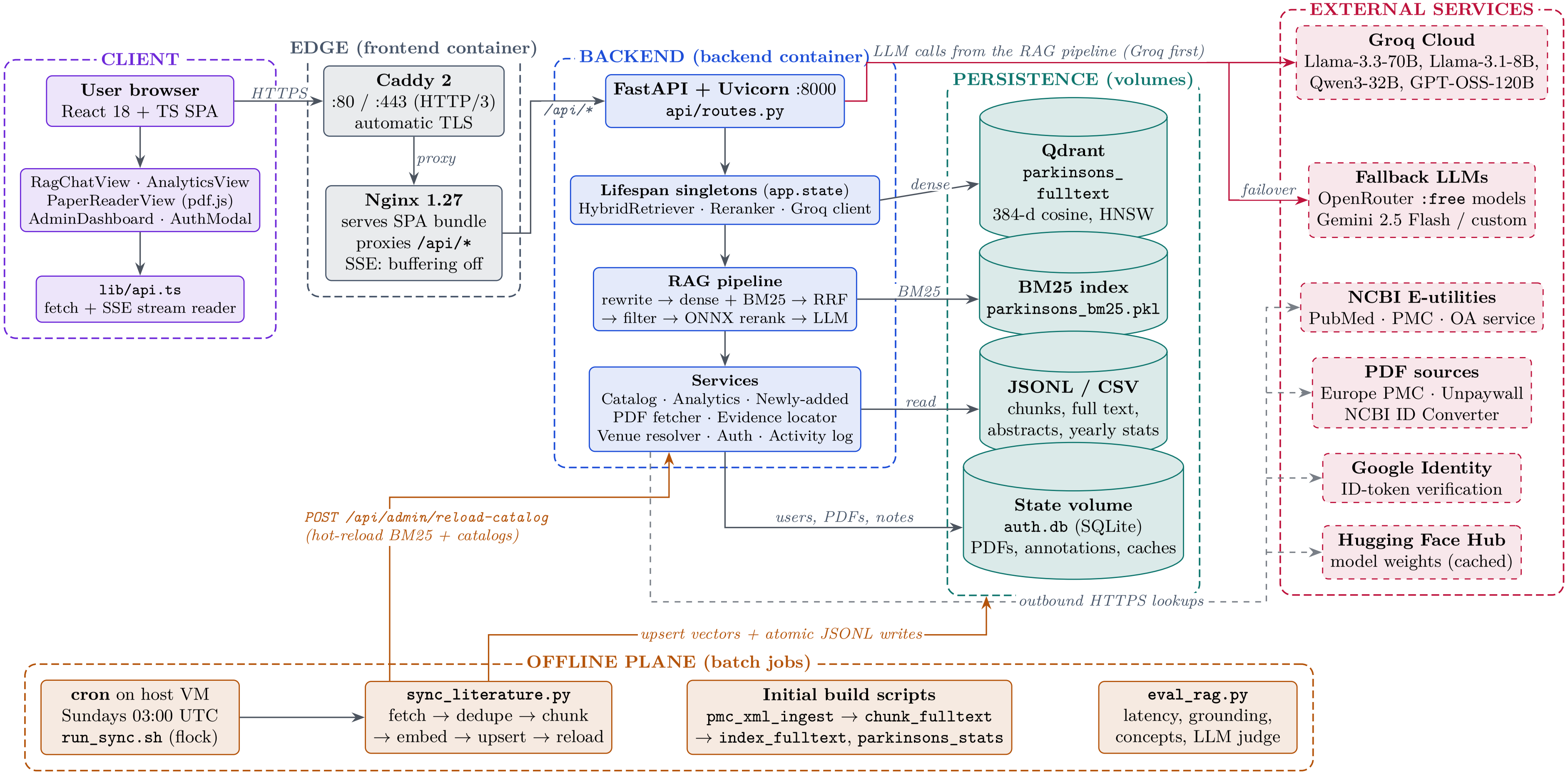
\begin{sidewaysfigure}
  \centering
  \resizebox{\textheight}{!}{\begin{tikzpicture}[x=1.13cm,y=1cm, font=\footnotesize]
\node[box=violet, minimum width=34mm] (browser) at (0,0) {\textbf{User browser}\\React 18 + TS SPA};
\node[box=violet, minimum width=34mm, font=\scriptsize] (views) at (0,-1.8) {RagChatView $\cdot$ AnalyticsView\\PaperReaderView (pdf.js)\\AdminDashboard $\cdot$ AuthModal};
\node[box=violet, minimum width=34mm, font=\scriptsize] (apits) at (0,-3.6) {\texttt{lib/api.ts}\\fetch + SSE stream reader};
\draw[arr] (browser) -- (views); \draw[arr] (views) -- (apits);
\node[box=slate, minimum width=32mm] (caddy) at (4.4,0) {\textbf{Caddy 2}\\:80 / :443 (HTTP/3)\\automatic TLS};
\node[box=slate, minimum width=32mm] (nginx) at (4.4,-2.4) {\textbf{Nginx 1.27}\\serves SPA bundle\\proxies \texttt{/api/*}\\SSE: buffering off};
\node[box=brand, minimum width=40mm] (fastapi) at (9.4,0) {\textbf{FastAPI + Uvicorn} :8000\\\texttt{api/routes.py}};
\node[box=brand, minimum width=40mm, font=\scriptsize] (life) at (9.4,-1.8) {\textbf{Lifespan singletons} (\texttt{app.state})\\HybridRetriever $\cdot$ Reranker $\cdot$ Groq client};
\node[box=brand, minimum width=40mm, font=\scriptsize] (rag) at (9.4,-3.6) {\textbf{RAG pipeline}\\rewrite $\rightarrow$ dense + BM25 $\rightarrow$ RRF\\$\rightarrow$ filter $\rightarrow$ ONNX rerank $\rightarrow$ LLM};
\node[box=brand, minimum width=40mm, font=\scriptsize] (svc) at (9.4,-5.6) {\textbf{Services}\\Catalog $\cdot$ Analytics $\cdot$ Newly-added\\PDF fetcher $\cdot$ Evidence locator\\Venue resolver $\cdot$ Auth $\cdot$ Activity log};
\draw[arr] (fastapi) -- (life); \draw[arr] (life) -- (rag); \draw[arr] (rag) -- (svc);
\node[db=teal, minimum width=34mm] (qdrant) at (15.0,-1.5) {\textbf{Qdrant}\\\texttt{parkinsons\_}\\\texttt{fulltext}\\384-d cosine, HNSW};
\node[db=teal, minimum width=34mm] (bm25) at (15.0,-3.6) {\textbf{BM25 index}\\\texttt{parkinsons\_bm25.pkl}};
\node[db=teal, minimum width=34mm] (files) at (15.0,-5.6) {\textbf{JSONL / CSV}\\chunks, full text,\\abstracts, yearly stats};
\node[db=teal, minimum width=34mm] (state) at (15.0,-7.75) {\textbf{State volume}\\\texttt{auth.db} (SQLite)\\PDFs, annotations, caches};
\node[ext=rose, minimum width=36mm] (groq) at (20.6,0.7) {\textbf{Groq Cloud}\\Llama-3.3-70B, Llama-3.1-8B,\\Qwen3-32B, GPT-OSS-120B};
\node[ext=rose, minimum width=36mm] (fallb) at (20.6,-1.8) {\textbf{Fallback LLMs}\\OpenRouter \texttt{:free} models\\Gemini 2.5 Flash / custom};
\node[ext=rose, minimum width=36mm] (ncbi) at (20.6,-3.75) {\textbf{NCBI E-utilities}\\PubMed $\cdot$ PMC $\cdot$ OA service};
\node[ext=rose, minimum width=36mm] (pdfsrc) at (20.6,-5.3) {\textbf{PDF sources}\\Europe PMC $\cdot$ Unpaywall\\NCBI ID Converter};
\node[ext=rose, minimum width=36mm] (google) at (20.6,-6.85) {\textbf{Google Identity}\\ID-token verification};
\node[ext=rose, minimum width=36mm] (hf) at (20.6,-8.2) {\textbf{Hugging Face Hub}\\model weights (cached)};
\node[box=amber, minimum width=36mm] (cron) at (0,-11.2) {\textbf{cron} on host VM\\Sundays 03:00 UTC\\\texttt{run\_sync.sh} (flock)};
\node[box=amber, minimum width=42mm] (sync) at (5.6,-11.2) {\textbf{\texttt{sync\_literature.py}}\\fetch $\rightarrow$ dedupe $\rightarrow$ chunk\\$\rightarrow$ embed $\rightarrow$ upsert $\rightarrow$ reload};
\node[box=amber, minimum width=40mm] (ingest) at (11.4,-11.2) {\textbf{Initial build scripts}\\\texttt{pmc\_xml\_ingest} $\rightarrow$ \texttt{chunk\_fulltext}\\$\rightarrow$ \texttt{index\_fulltext}, \texttt{parkinsons\_stats}};
\node[box=amber, minimum width=36mm] (eval) at (17.0,-11.2) {\textbf{\texttt{eval\_rag.py}}\\latency, grounding,\\concepts, LLM judge};
\draw[arr] (cron) -- (sync);

\begin{scope}[on background layer]
\node[group=violet, fit=(browser)(views)(apits)] (gc) {};
\node[group=slate, fit=(caddy)(nginx)] (ge) {};
\node[group=brand, fit=(fastapi)(life)(rag)(svc)] (gb) {};
\node[group=teal, fit=(qdrant)(bm25)(files)(state)] (gd) {};
\node[group=rose, fit=(groq)(fallb)(ncbi)(pdfsrc)(google)(hf)] (gx) {};
\node[group=amber, fit=(cron)(sync)(ingest)(eval)] (go) {};
\end{scope}
\node[grouptitle=violet] at (gc.north) {CLIENT};
\node[grouptitle=slate] at (ge.north) {EDGE (frontend container)};
\node[grouptitle=brand] at (gb.north) {BACKEND (backend container)};
\node[grouptitle=teal] at (gd.north) {PERSISTENCE (volumes)};
\node[grouptitle=rose] at (gx.north) {EXTERNAL SERVICES};
\node[grouptitle=amber] at (go.north) {OFFLINE PLANE (batch jobs)};

\draw[arr] (browser) -- node[lbl,above]{HTTPS} (caddy);
\draw[arr] (caddy) -- node[lbl,right]{proxy} (nginx);
\draw[arr] (nginx.east) -- ++(0.45,0) |- node[lbl,pos=0.75,below]{\texttt{/api/*}} (fastapi.west);
\draw[arr] (life.east) -- node[lbl,above]{dense} (qdrant.west);
\draw[arr] (rag.east) -- node[lbl,above]{BM25} (bm25.west);
\draw[arr] (svc.east) -- node[lbl,above]{read} (files.west);
\draw[arr] (svc.south) |- node[lbl,pos=0.75,above]{users, PDFs, notes} (state.west);
\draw[arr, rose] (fastapi.east) -- ++(0.35,0) |- node[lbl,above,pos=0.7]{LLM calls from the RAG pipeline (Groq first)} (groq.west);
\draw[arr, rose] (17.5,0.7) |- node[lbl,pos=0.75,above]{failover} (fallb.west);
\draw[darr] (svc.south) ++(-1.2,0) |- (13.0,-9.1) -| (18.1,-3.75) -- (ncbi.west);
\draw[darr] (18.1,-5.3) -- (pdfsrc.west);
\draw[darr] (18.1,-6.85) -- (google.west);
\draw[darr] (18.1,-8.2) -- (hf.west);
\node[lbl] at (15.6,-9.1) {outbound HTTPS lookups};
\draw[arr, amber] (sync.north) |- (13.6,-9.7) -- (13.6,0 |- gd.south);
\node[lbl, text=amber] at (10.3,-9.7) {upsert vectors + atomic JSONL writes};
\draw[arr, amber] ($(sync.north west)+(0.4,0)$) |- (8.5,-7.2) -- (8.5,0 |- svc.south);
\node[lbl, text=amber, align=left] at (4.6,-7.75) {\texttt{POST /api/admin/reload-catalog}\\(hot-reload BM25 + catalogs)};
\end{tikzpicture}}
  \caption{System architecture: browser client, edge proxies (Caddy, Nginx), the FastAPI backend with in-memory singletons, persistent stores (Qdrant, BM25 index, JSONL catalogs, SQLite), external services (NCBI E-utilities, PDF sources, LLM providers), and the offline ingest, synchronisation and evaluation plane.}
  \label{fig:system}
\end{sidewaysfigure}

Architecturally, the system separates an \emph{offline plane} (ingestion, chunking, embedding, indexing and scheduled synchronisation) from an \emph{online plane} (a FastAPI service that serves chat, analytics and the reader). Figure~\ref{fig:system} shows all components.

\section{Corpus construction}\label{sec:corpus}

\subsection{Topic-balanced full-text corpus}

Full texts are obtained as JATS XML from PubMed Central through NCBI E-utilities. Rather than taking the top-$N$ papers for a single query, which would over-represent the most-published sub-fields, the corpus is built from topic quotas. Each query combines \verb|("Parkinson's disease"[Title/Abstract] OR "Parkinson disease"[MeSH])| with a topic clause and the PMC \verb|"open access"[filter]|. The five seed topics are oligodendrocytes, myelination, $\alpha$-synuclein, biomarkers, and landmark reviews and clinical trials. Each topic over-fetches $1.5\times$ its quota of 100 and drops PMC identifiers already claimed by an earlier topic, so papers are unique and every chunk carries a \texttt{topic} label used for filtering. Restricting the full-text index to the open-access subset makes every passage legally redistributable and viewable in the reader.

\subsection{Structure-aware chunking}

\begin{figure}[t]
  \centering
  \resizebox{0.95\linewidth}{!}{\begin{tikzpicture}[x=1cm,y=1cm, font=\footnotesize]
\node[ext=rose, minimum width=28mm] (pmc) at (0,0) {NCBI PMC \texttt{esearch}\\open-access filter};
\node[box=amber, minimum width=28mm] (quota) at (3.7,0) {5 topic queries\\$\times$ 100 papers\\(1.5$\times$ over-fetch)};
\node[box=amber, minimum width=28mm] (dedupe) at (7.4,0) {Cross-topic dedup\\(\texttt{seen\_ids})};
\node[ext=rose, minimum width=28mm] (efetch) at (11.1,0) {\texttt{efetch} JATS XML\\batches of 25};
\node[box=brand, minimum width=32mm] (jats) at (11.1,-2.2) {\texttt{parse\_jats\_article}\\lxml XPath};
\node[doc, text width=42mm] (meta) at (6.3,-1.7) {IDs, title, year, topic};
\node[doc, text width=42mm] (abs) at (6.3,-2.5) {abstract text};
\node[doc, text width=42mm] (secs) at (6.3,-3.3) {body \texttt{<sec>}: heading + paragraphs};
\node[doc, text width=42mm] (tbls) at (6.3,-4.1) {\texttt{<table-wrap>}: rows as \texttt{a | b | c}};
\node[db=teal, minimum width=32mm] (ft) at (1.4,-2.9) {\texttt{parkinsons\_}\\\texttt{fulltext.jsonl}\\($\approx$500 papers, 22.8\,MB)};
\node[box=slate, minimum width=60mm] (alt) at (7.9,-5.6) {\textit{Earlier path:} PMC OA service $\rightarrow$ PDF download (\texttt{\%PDF} check)\\$\rightarrow$ \textbf{GROBID} TEI XML $\rightarrow$ same abstract / sections / tables record};
\draw[arr] (pmc) -- (quota); \draw[arr] (quota) -- (dedupe); \draw[arr] (dedupe) -- (efetch);
\draw[arr] (efetch) -- (jats);
\foreach \n in {meta,abs,secs,tbls} { \draw[arr] (jats.west) -- (\n.east); \draw[arr] (\n.west) -- (ft.east); }
\draw[darr] (alt.west) -| (ft.south);
\end{tikzpicture}}\\[6pt]
  \resizebox{0.95\linewidth}{!}{\begin{tikzpicture}[x=1cm,y=1cm, font=\footnotesize]
\node[box=brand, minimum width=24mm] (paper) at (0,0) {One paper\\record};
\node[box=teal, minimum width=34mm] (a) at (3.6,1.3) {Abstract\\\texttt{chunk\_type=abstract}};
\node[box=teal, minimum width=34mm] (s) at (3.6,0) {Each body section\\\texttt{chunk\_type=section}};
\node[box=teal, minimum width=34mm] (t) at (3.6,-1.3) {Each table\\\texttt{chunk\_type=table}};
\node[box=amber, minimum width=40mm] (split) at (8.2,0) {\texttt{RecursiveCharacter-}\\\texttt{TextSplitter}\\1000 chars, overlap 150\\split on paragraph $\rightarrow$ line\\$\rightarrow$ sentence $\rightarrow$ word};
\node[box=violet, minimum width=34mm] (pref) at (12.6,0) {Prefix\\\texttt{[Title | Section]}\\+ deterministic\\\texttt{chunk\_id}};
\draw[arr] (paper.east) -- (a.west); \draw[arr] (paper.east) -- (s.west); \draw[arr] (paper.east) -- (t.west);
\draw[arr] (a.east) -- (split.west); \draw[arr] (s.east) -- (split.west); \draw[arr] (t.east) -- (split.west);
\draw[arr] (split) -- (pref);
\end{tikzpicture}}
  \caption{Top: full-text ingestion from PMC JATS XML (an earlier version parsed PDFs with GROBID \cite{grobid}). Bottom: section-, abstract- and table-aware chunking.}
  \label{fig:ingest}
\end{figure}
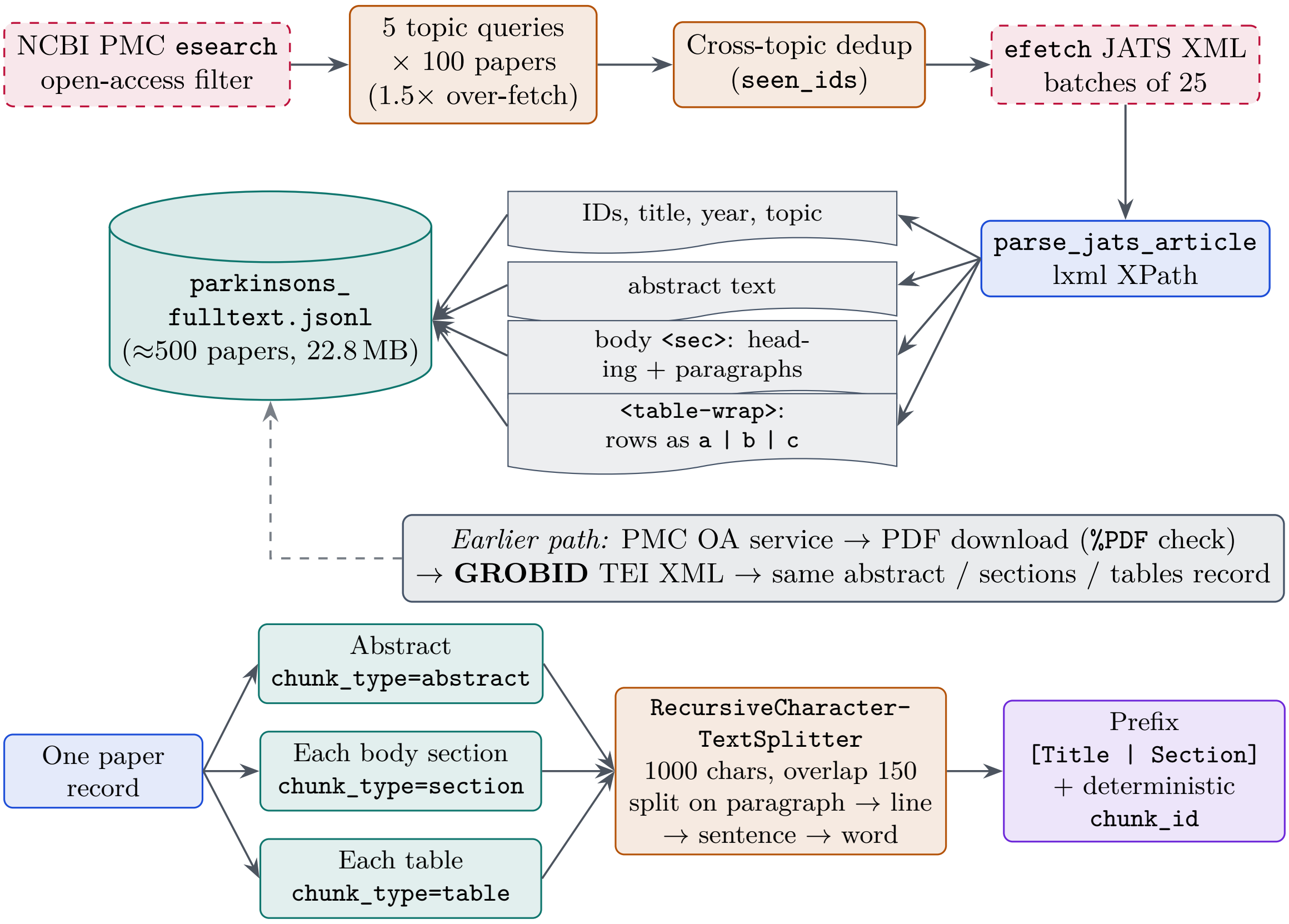

Each paper is split first by its own structure (abstract, each body section, each table) and only then by a recursive character splitter (1{,}000 characters, 150 overlap) within a structural unit (Figure~\ref{fig:ingest}). Two choices matter in practice:
\begin{itemize}
  \item \textbf{Context headers.} Every chunk begins with \texttt{[Paper title | Section heading]}, so short passages are embedded and keyword-matched with knowledge of where they come from (e.g.\ \emph{Results} rather than \emph{Introduction}).
  \item \textbf{Tables as text.} Table rows are serialised as pipe-separated cells, so quantitative results (sensitivities, odds ratios) become retrievable.
\end{itemize}
Chunk identifiers are deterministic (\texttt{\{pmid\}\_sec\{s\}\_\{c\}}, \texttt{\{pmid\}\_tbl\{t\}\_\{c\}}, \texttt{\{pmid\}\_abs\_\{i\}}) and are hashed with UUID5 into vector-store point IDs, which makes re-indexing idempotent.

\subsection{Corpus statistics}

Table~\ref{tab:corpus} summarises the indexed corpus in the snapshot analysed for this paper. The full-text index is complemented by an abstract-level catalog used by the Paper Reader. Because the synchronisation job (Section~\ref{sec:sync}) adds papers continuously, the live catalog is larger: it listed 1{,}348 papers in December 2026.

\begin{table}[t]
  \centering
  \small
  \caption{Indexed corpus (snapshot analysed for this paper).}
  \label{tab:corpus}
  \begin{tabular}{@{}lr@{}}
    \toprule
    \textbf{Item} & \textbf{Count} \\
    \midrule
    Open-access full-text papers (PMC) & 499 \\
    Retrievable chunks, total & 32{,}095 \\
    \quad body-section chunks & 29{,}023 \\
    \quad table chunks & 1{,}915 \\
    \quad abstract chunks & 1{,}157 \\
    Chunks per seed topic: & \\
    \quad Myelination & 6{,}881 \\
    \quad $\alpha$-Synuclein & 6{,}618 \\
    \quad Landmark reviews \& trials & 6{,}499 \\
    \quad Oligodendrocytes & 6{,}460 \\
    \quad Biomarkers & 5{,}637 \\
    Vectors in the Qdrant index & 32{,}059 \\
    Additional abstract-only catalog records & 864 \\
    Live catalog size (December 2026) & 1{,}348 \\
    \bottomrule
  \end{tabular}
\end{table}

\begin{figure}[t]
  \centering
  \includegraphics[width=\linewidth]{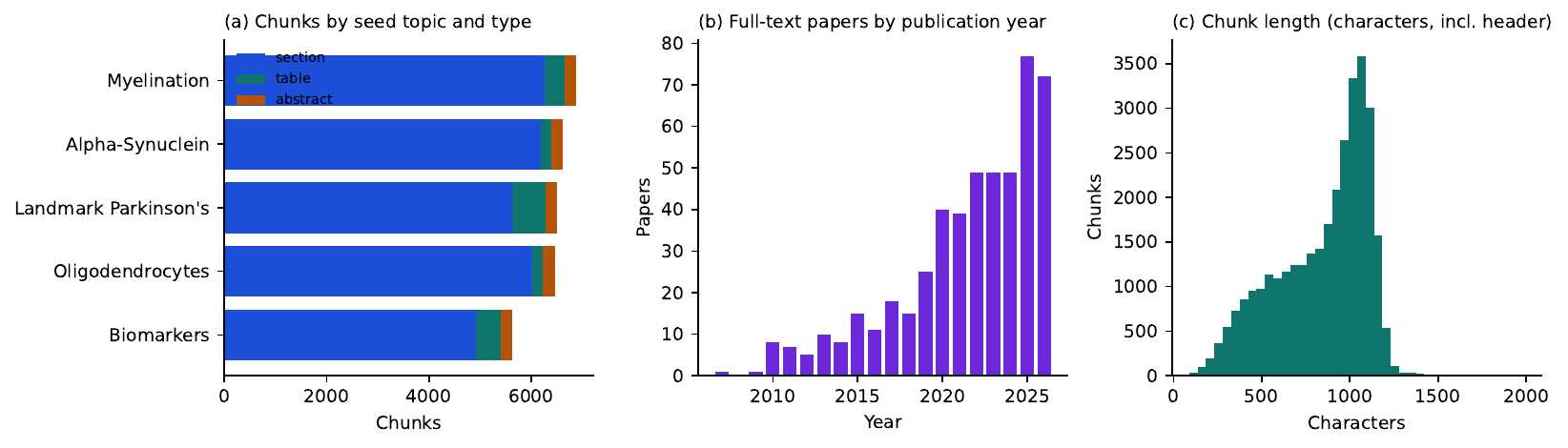}
  \caption{Composition of the full-text index: (a) chunks per seed topic, split by chunk type; (b) full-text papers by publication year; (c) distribution of chunk lengths.}
  \label{fig:corpus}
\end{figure}

Figure~\ref{fig:corpus} shows the composition of the index. Body sections make up 90\% of chunks; tables contribute 1{,}915 chunks that would be lost by abstract-only indexing. The full-text papers span 2007--2026, with a median publication year of 2022 and 75\% published in 2020 or later, so the index is weighted towards recent work. Chunks have a median length of 921 characters (mean 845, including the context header), close to the 1{,}000-character target.

\section{Retrieval-augmented generation pipeline}\label{sec:rag}

\begin{figure}[p]
  \centering
  \adjustbox{max width=\linewidth,max totalheight=0.85\textheight}{\begin{tikzpicture}[x=1cm,y=1cm, font=\footnotesize]
\node[box=violet, minimum width=56mm] (q) at (0,0) {\textbf{User question} + last turns of history + optional year/topic filters};
\node[box=amber, minimum width=56mm] (acr) at (0,-1.3) {\textbf{1a. Acronym expansion}: PD, a-syn, OLG, MSA, DLB, CKD};
\node[dec] (pr) at (0,-2.8) {history AND\\pronoun?};
\node[box=amber, minimum width=40mm] (llmrw) at (5.2,-2.8) {\textbf{1b. LLM rewrite}\\\texttt{llama-3.1-8b-instant}\\temperature 0, last 4 turns};
\node[box=amber, minimum width=56mm] (clean) at (0,-4.4) {\textbf{1c. Clean query}: strip AND/OR/NOT, quotes, brackets};
\node[box=brand, minimum width=38mm] (emb) at (-2.6,-5.9) {\textbf{2a. Embed query}\\bge-small, 384-d, normalised};
\node[box=brand, minimum width=38mm] (tok) at (2.6,-5.9) {\textbf{2b. Tokenise}\\lower-case regex \texttt{\textbackslash w+}};
\node[db=teal, minimum width=34mm] (qd) at (-2.6,-7.6) {\textbf{Qdrant} cosine kNN\\top 50 chunks};
\node[db=teal, minimum width=34mm] (bm) at (2.6,-7.6) {\textbf{BM25 Okapi}\\top 50, score $>0$};
\node[box=green, minimum width=56mm] (rrf) at (0,-9.4) {\textbf{3. Reciprocal Rank Fusion}: $\sum_r 1/(60+\mathrm{rank}_r)$ over both lists};
\node[box=green, minimum width=56mm] (flt) at (0,-10.7) {\textbf{4. Metadata filter}: year range / topics (unfiltered if empty)};
\node[box=rose, minimum width=56mm] (rr) at (0,-12.2) {\textbf{5. Cross-encoder rerank} (ONNX MiniLM-L6)\\top 15 $\times$ (title + 400 chars), 2\,s timeout, keep score $>-4.5$};
\node[box=slate, minimum width=40mm] (fb) at (6.9,-12.2) {\textbf{Fallback scorer}\\$0.55\,\widehat{\mathrm{RRF}} + 0.45\,\mathrm{overlap}$\\if ONNX slow/unavailable};
\node[box=violet, minimum width=56mm] (ctx) at (0,-13.7) {\textbf{6. Numbered context}: \texttt{[i] Title (year) | PMID | Section}};
\node[box=brand, minimum width=56mm] (gen) at (0,-15.0) {\textbf{7. Grounded generation}: excerpts only, cite \texttt{[n]}\\Llama-3.3-70B via Groq, temp 0.1, max 2048 tokens};
\node[box=violet, minimum width=56mm] (out) at (0,-16.4) {\textbf{8. SSE stream}: status $\rightarrow$ sources $\rightarrow$ tokens $\rightarrow$ done};
\draw[arr] (q) -- (acr); \draw[arr] (acr) -- (pr);
\draw[arr] (pr) -- node[lbl,above]{yes} (llmrw);
\draw[arr] (pr) -- node[lbl,right]{no} (clean);
\draw[arr] (llmrw) |- (clean);
\draw[arr] (clean.south -| emb) -- (emb); \draw[arr] (clean.south -| tok) -- (tok);
\draw[arr] (emb) -- (qd); \draw[arr] (tok) -- (bm);
\draw[arr] (qd) -- (rrf.north -| qd); \draw[arr] (bm) -- (rrf.north -| bm);
\draw[arr] (rrf) -- (flt); \draw[arr] (flt) -- (rr);
\draw[darr] (rr) -- (fb);
\draw[arr] (rr) -- (ctx);
\draw[darr] (fb) |- (ctx);
\draw[arr] (ctx) -- (gen); \draw[arr] (gen) -- (out);
\end{tikzpicture}}
  \caption{The online RAG pipeline executed for each request (\texttt{POST /api/chat/stream}).}
  \label{fig:rag}
\end{figure}
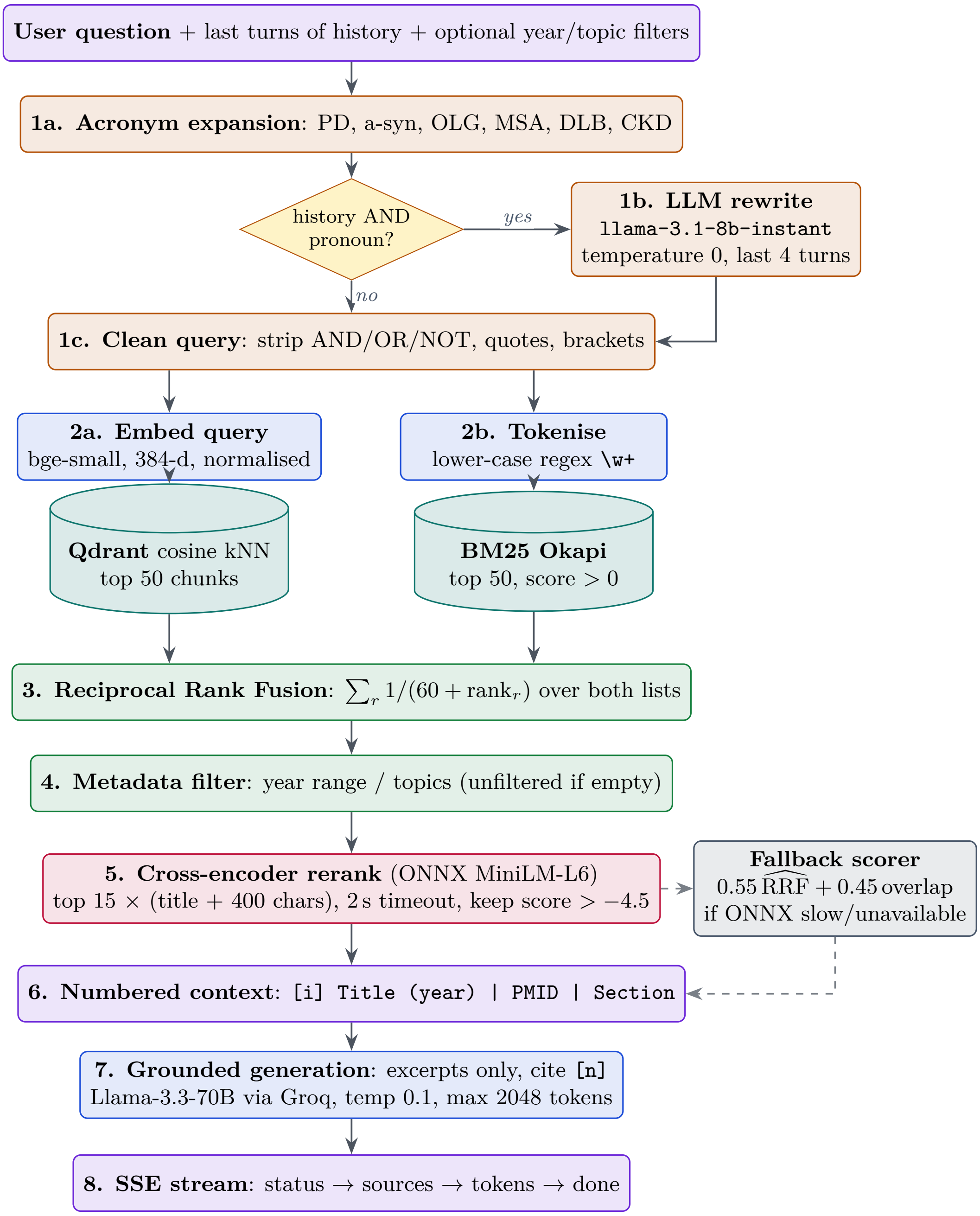

Figure~\ref{fig:rag} shows the eight stages executed for every question. Table~\ref{tab:params} lists the parameters.

\begin{figure}[t]
  \centering
  \begin{subfigure}[t]{0.49\linewidth}\includegraphics[width=\linewidth]{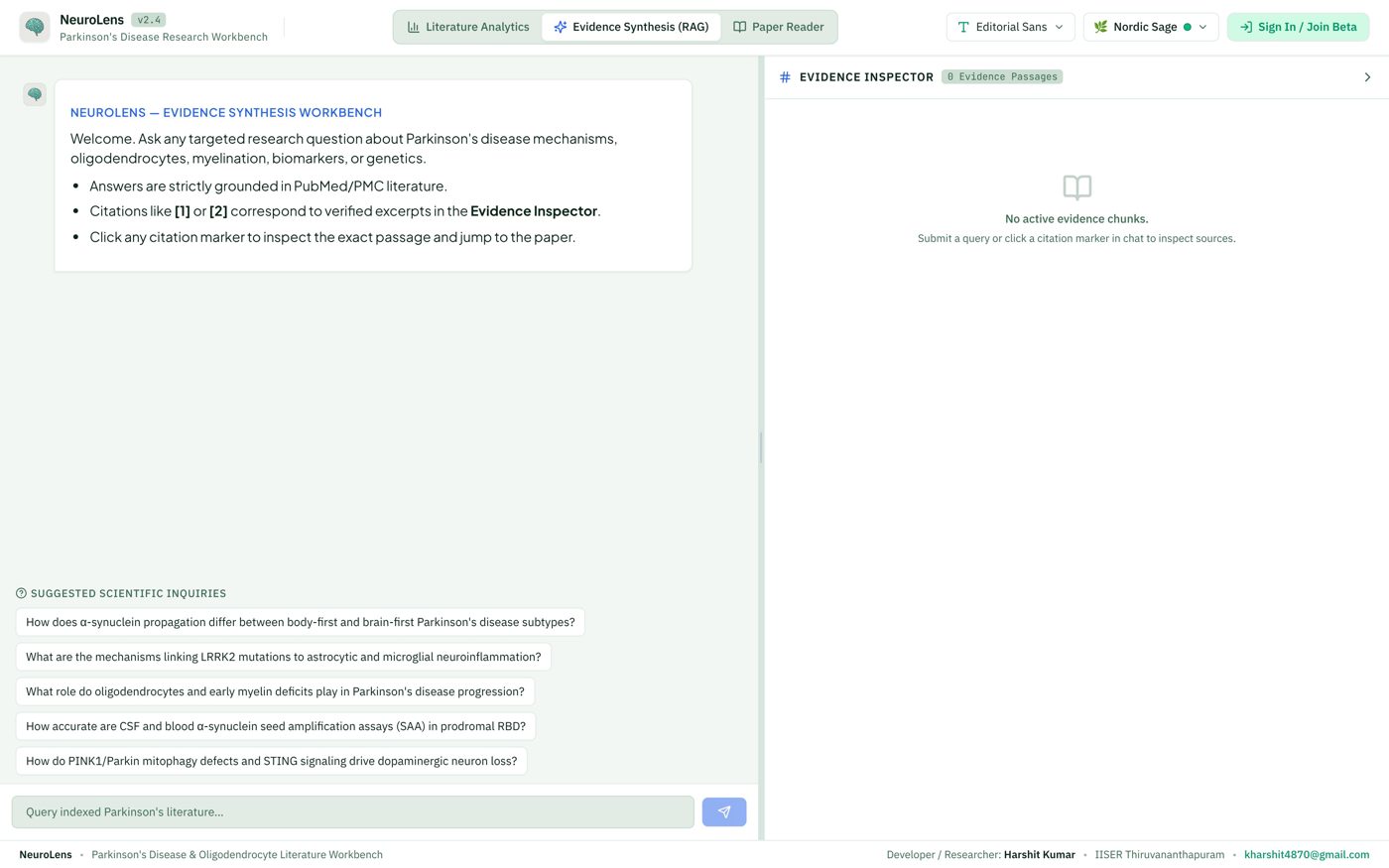}\caption{Start screen with suggested research questions.}\end{subfigure}\hfill
  \begin{subfigure}[t]{0.49\linewidth}\includegraphics[width=\linewidth]{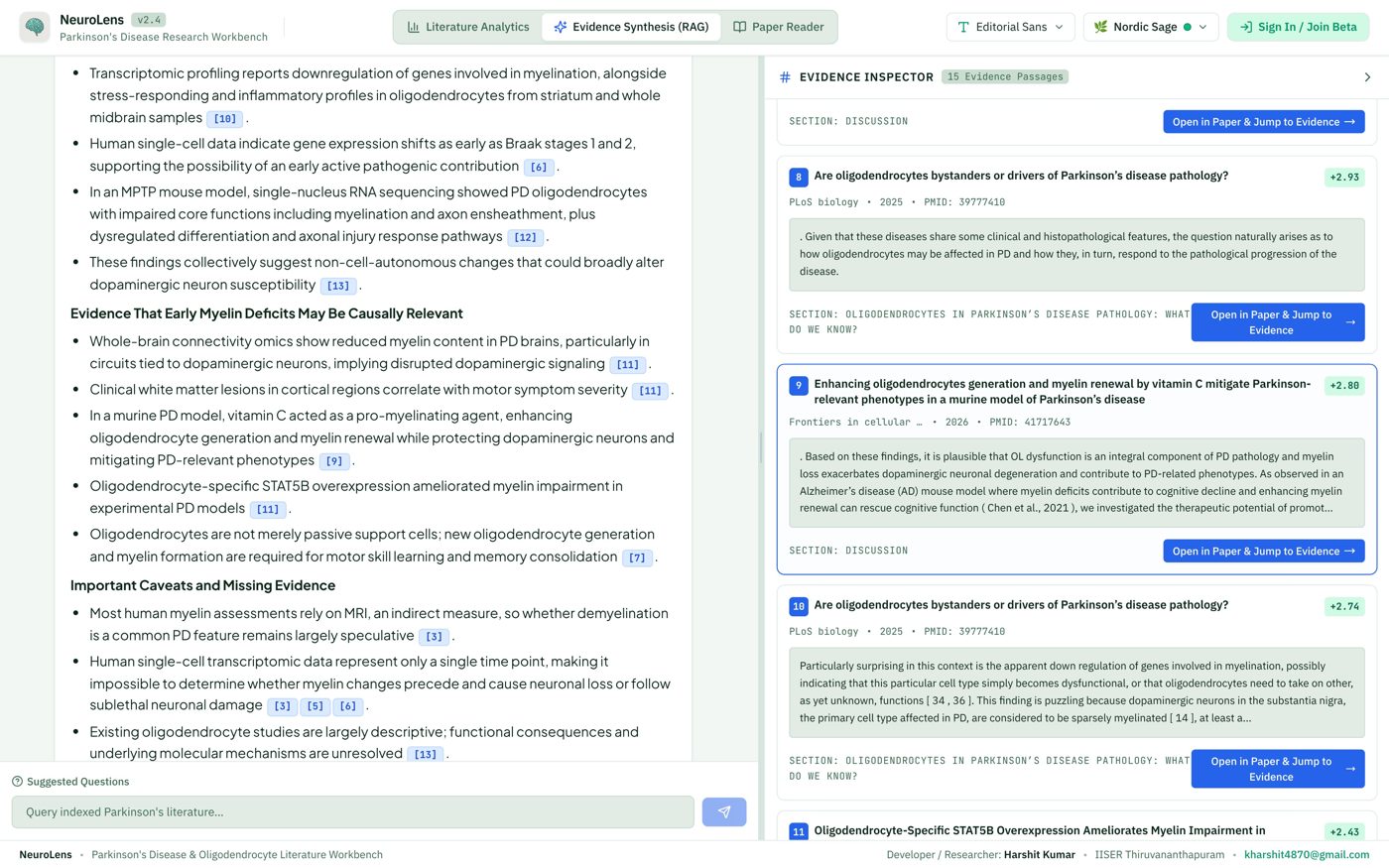}\caption{Cited answer (left) and ranked evidence cards (right).}\end{subfigure}
  \caption{The Evidence Synthesis workspace. Each evidence card shows the paper title, journal, year, PMID, section and the passage itself, with its reranker score and a button that opens the paper at that passage.}
  \label{fig:chat}
\end{figure}

\paragraph{1. Query understanding.} Domain acronyms are expanded by rule (PD $\rightarrow$ Parkinson's disease, a-syn $\rightarrow$ alpha-synuclein, OLG $\rightarrow$ oligodendrocytes, MSA, DLB). Only if the conversation has history \emph{and} the question contains an anaphoric pronoun (\emph{it, they, their, this, these, those}) does a small, fast LLM rewrite it into a standalone query using the last four turns. Restricting rewriting to these cases keeps latency low for the common first question.

\paragraph{2. Hybrid retrieval.} The query is embedded with \texttt{BAAI/bge-small-en-v1.5} \cite{xiao2023bge} (384 dimensions, L2-normalised, so cosine similarity equals the dot product) and searched in a Qdrant \cite{qdrant} collection using an HNSW index \cite{malkov2018hnsw}. In parallel it is scored against all chunks with BM25 Okapi \cite{robertson2009bm25}:
\begin{equation}
\mathrm{BM25}(D,Q)=\sum_{i=1}^{n}\mathrm{IDF}(q_i)\,\frac{f(q_i,D)\,(k_1+1)}{f(q_i,D)+k_1\!\left(1-b+b\,\frac{|D|}{\mathrm{avgdl}}\right)},\qquad k_1=1.5,\; b=0.75 .
\end{equation}
Each retriever returns its top 50 chunks. Dense retrieval captures paraphrase (``myelin loss'' $\approx$ ``demyelination''); BM25 captures exact tokens such as \emph{GBA1}, \emph{LRRK2} or \emph{RT-QuIC}, which embedding models can blur.

\paragraph{3. Reciprocal Rank Fusion.} Cosine and BM25 scores live on incompatible scales, so ranks are fused instead \cite{cormack2009rrf}:
\begin{equation}
\mathrm{RRF}(d)=\sum_{r\in\{\text{dense},\,\text{bm25}\}}\frac{1}{k+\mathrm{rank}_r(d)},\qquad k=60 .
\end{equation}
A chunk found by both retrievers accumulates two terms and rises; a chunk found by only one still survives.

\paragraph{4. Metadata filtering.} Optional year and topic filters chosen in the interface are applied to the fused list. If filtering would remove every candidate, the unfiltered list is kept, so an over-tight filter never yields an empty answer.

\paragraph{5. Cross-encoder reranking.} The top 15 fused candidates are re-scored jointly with the query by a cross-encoder \cite{nogueira2019passage} (\texttt{ms-marco-MiniLM-L-6-v2} \cite{wang2020minilm,bajaj2016msmarco}) run with ONNX Runtime on CPU, using the title plus the first 400 characters of each passage. Passages with a logit above $-4.5$ are kept. The call has a hard 2-second timeout. If the model is unavailable or times out, a fast heuristic is used instead:
\begin{equation}
s(d)=10\left(0.55\,\frac{\mathrm{RRF}(d)}{\max_{d'}\mathrm{RRF}(d')}+0.45\,\frac{|T_q\cap T_d|}{|T_q|}\right),
\end{equation}
where $T_q$ and $T_d$ are content-word sets of the query and passage after removing stop-words and over-frequent domain words such as \emph{parkinson} and \emph{disease}.

\paragraph{6. Context construction.} Surviving passages are formatted as a numbered evidence block, each with title, year, PMID and section. The \emph{same ordered list} is sent to the browser as the source list, so citation $[n]$ in the answer always corresponds to source card $n$.

\paragraph{7. Grounded generation.} A hosted LLM (Llama~3.3~70B \cite{grattafiori2024llama3} by default; temperature 0.1; at most 2{,}048 output tokens) is instructed to answer only from the numbered excerpts, cite with bracketed numbers, organise the answer under headings with bullet points and compact comparison tables, and state explicitly what the excerpts do not cover. If retrieval returns nothing, the API answers ``insufficient evidence in the indexed literature'' without calling the LLM. A model-resolution layer checks the provider's live model list, falls back through a ranked list of models when one is retired, and fails over to other OpenAI-compatible providers when one is unavailable.

\paragraph{Optional guardrails.} A guardrail module, switched on by the \texttt{ENABLE\_GUARDRAILS} setting and off by default in the public deployment, adds three checks around the pipeline. (i) \emph{Input sanitisation} removes control and zero-width characters, neutralises common prompt-injection patterns (instructions to ignore the system prompt, role hijacking, delimiter injection) and truncates queries at 2{,}000 characters. (ii) An \emph{abstention gate} runs after retrieval and before any LLM call. It declines the question if the best reranker scores fall below the relevance threshold ($-4.5$ logits), if fewer than 48\% of the query's salient terms appear in the top passages, or if the query names a specific identifier (such as a drug or assay code) that no retrieved passage contains. (iii) A \emph{citation check} after generation removes bracketed citations that point outside the retrieved list and flags sentences whose words overlap less than 15\% with the passage they cite. Section~\ref{sec:guard} evaluates the gate.

\paragraph{8. Streaming.} Results are delivered over Server-Sent Events. Status events report the current stage; the source list is sent \emph{before} the answer so the Evidence Inspector fills while the model is still writing; answer tokens follow; and heartbeat comments every 3\,s keep proxies from closing idle connections. All blocking work runs in worker threads so one slow request does not stall others.

\begin{table}[t]
  \centering
  \small
  \caption{Main pipeline parameters.}
  \label{tab:params}
  \begin{tabular}{@{}ll@{}}
    \toprule
    \textbf{Parameter} & \textbf{Value} \\
    \midrule
    Chunk size / overlap & 1{,}000 / 150 characters \\
    Embedding model / dimension & \texttt{BAAI/bge-small-en-v1.5} / 384 \\
    Vector store / distance & Qdrant (HNSW) / cosine \\
    Dense top-$k$ / BM25 top-$k$ & 50 / 50 \\
    BM25 $k_1$ / $b$ & 1.5 / 0.75 \\
    RRF constant $k$ & 60 \\
    Reranker / candidates / passage length & \texttt{ms-marco-MiniLM-L-6-v2} (ONNX) / 15 / 400 chars \\
    Reranker threshold / timeout & $-4.5$ / 2.0\,s \\
    Query-rewrite model / temperature & \texttt{llama-3.1-8b-instant} / 0.0 \\
    Generation model / temperature / max tokens & \texttt{llama-3.3-70b-versatile} / 0.1 / 2{,}048 \\
    \bottomrule
  \end{tabular}
\end{table}

\section{Evidence-linked reading}\label{sec:reader}

The reader closes the loop from a claim back to its source. When the user clicks ``Open in Paper \& Jump to Evidence'' on a source card, the backend first resolves a PDF through a cascade: local cache; identifier resolution (PMID $\leftrightarrow$ PMCID $\leftrightarrow$ DOI); the PMC open-access service, Europe PMC and Unpaywall; and, as a last resort, rendering the JATS XML itself into a PDF. It then searches the PDF text layer for overlapping five-word phrases of the cited passage, page by page, and returns the matching page. In the browser, a pdf.js viewer opens that page and a fuzzy text matcher highlights the passage. A ``Jump to Match'' bar steps through multiple matches.

\begin{figure}[t]
  \centering
  \begin{subfigure}[t]{\linewidth}\centering\includegraphics[width=0.8\linewidth]{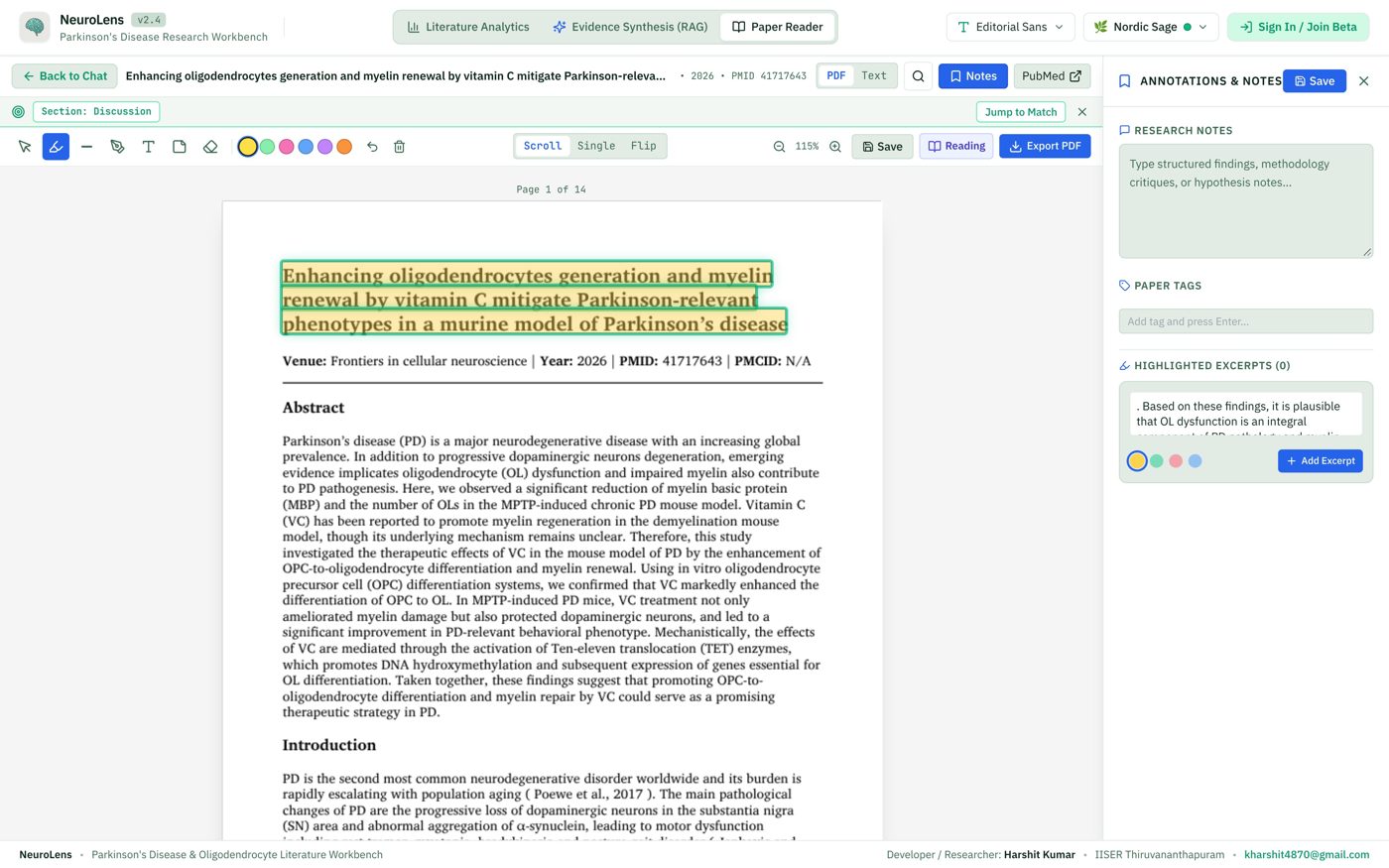}\caption{PDF view with annotation toolbar and the notes panel (research notes, tags and saved excerpts).}\end{subfigure}\\[4pt]
  \begin{subfigure}[t]{0.32\linewidth}\includegraphics[width=\linewidth]{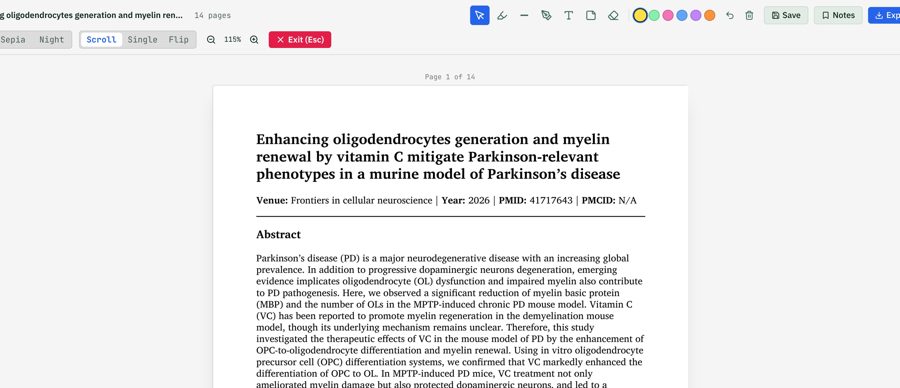}\caption{Day.}\end{subfigure}\hfill
  \begin{subfigure}[t]{0.32\linewidth}\includegraphics[width=\linewidth]{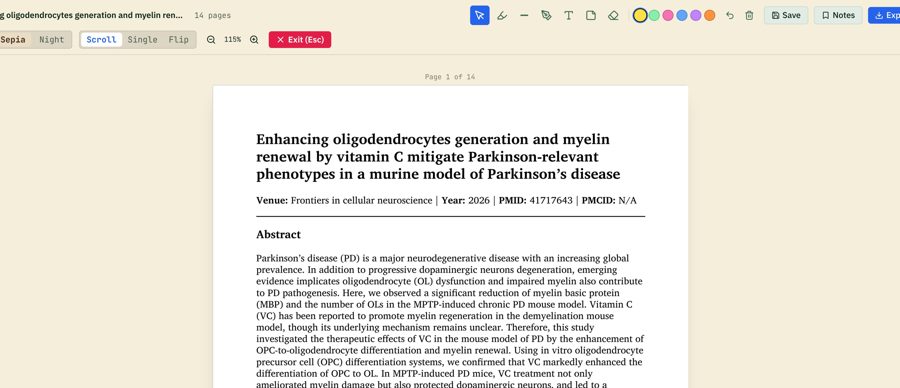}\caption{Sepia.}\end{subfigure}\hfill
  \begin{subfigure}[t]{0.32\linewidth}\includegraphics[width=\linewidth]{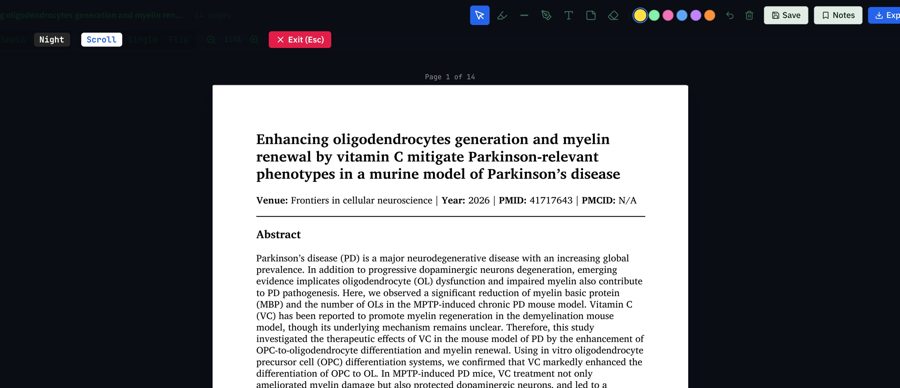}\caption{Night.}\end{subfigure}
  \caption{Reading and annotation in the Paper Reader: (a) annotation tools and notes; (b--d) the three focus-reading modes.}
  \label{fig:reader2}
\end{figure}

Because many PDFs are hard to read on screen, the reader also offers a \textbf{structured full-text view} built from the JATS XML: the paper appears as one card per section, the section containing the evidence is labelled, and the cited paragraph is highlighted. Users can search within a paper, highlight and draw on the PDF, attach notes, tags and saved excerpts, export an annotated PDF, and switch to a distraction-free reading mode (Figure~\ref{fig:reader2}).

\section{Continuous literature synchronisation}\label{sec:sync}

A static index goes stale quickly in a field that publishes about 30 papers a day. A synchronisation job, run by \texttt{cron} under a file lock, queries PubMed and PMC by Entrez date over a lookback window (2 days for a daily cadence, 8 days for weekly, 32 days for monthly; each includes one day of overlap so that nothing published at a boundary is missed). For each run it:
\begin{enumerate}
  \item removes records already in the catalog and upgrades papers that were previously abstract-only once their open-access full text appears;
  \item chunks and embeds the new texts with the same configuration as the initial build and upserts them under deterministic UUID5 point IDs, so re-running a sync is harmless;
  \item rewrites catalog files atomically (temporary file plus rename), refreshes the current year's statistics and journal names, and asks the API to hot-swap its BM25 index and catalogs so in-flight requests are never served a half-built index;
  \item records the run in an audit log and updates the ``Newly Added Papers'' list shown in the Analytics workspace.
\end{enumerate}
As an indication of volume, dry runs in late November 2026 found 142 candidate new PD records for a weekly window and 11 for a daily window.

\section{Literature analytics}\label{sec:analytics}

\begin{figure}[t]
  \centering
  \includegraphics[width=\linewidth]{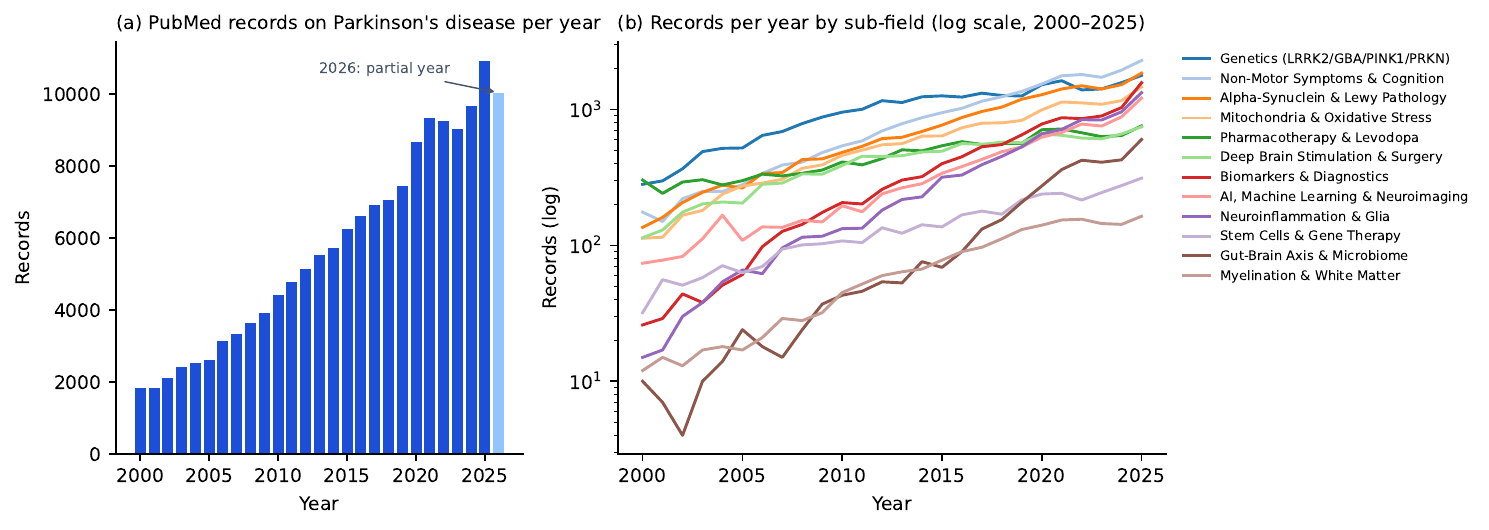}
  \caption{Publication trends computed by the analytics workspace from PubMed count queries. The 2026 bar covers only part of the year.}
  \label{fig:trends}
\end{figure}

For an overall PD query and 12 sub-fields (Table~\ref{tab:topics}), a count-only E-utilities search returns the number of PubMed records for every year from 2000 to 2026. The Analytics workspace plots these counts as stacked areas, ranks sub-fields by cumulative volume and by growth over a user-selected window, and links each sub-field, a set of experimental paradigms, short neurobiology primers, curated external reading and a directory of leading laboratories directly to the Evidence Synthesis workspace, so that an observation such as a rapidly growing sub-field becomes a cited question with one click. Overall, the data show PD output rising from 1{,}836 records in 2000 to 4{,}409 in 2010, 8{,}663 in 2020 and a peak of 10{,}913 in 2025 (Figure~\ref{fig:trends}a).

Growth is uneven across sub-fields (Figure~\ref{fig:trends}b, Table~\ref{tab:growth}). Comparing 2025 with 2000, records on neuroinflammation and glia grew about 89-fold, and records on biomarkers and on the gut--brain axis about 60-fold each. Pharmacotherapy and levodopa, the largest sub-field in 2000, grew only 2.5-fold. Sub-field queries overlap, so the counts should not be summed. They are intended to show relative trends, not a partition of the literature.

\begin{table}[t]
  \centering
  \small
  \caption{PubMed records per year for each sub-field in 2000 and 2025, sorted by fold change.}
  \label{tab:growth}
  \begin{tabular}{@{}lrrr@{}}
    \toprule
    \textbf{Sub-field} & \textbf{2000} & \textbf{2025} & \textbf{Fold change} \\
    \midrule
    Neuroinflammation \& glia & 15 & 1{,}333 & 88.9 \\
    Biomarkers \& diagnostics & 26 & 1{,}579 & 60.7 \\
    Gut--brain axis \& microbiome & 10 & 603 & 60.3 \\
    AI, machine learning \& neuroimaging & 74 & 1{,}215 & 16.4 \\
    Myelination \& white matter & 12 & 164 & 13.7 \\
    Alpha-synuclein \& Lewy pathology & 136 & 1{,}857 & 13.7 \\
    Non-motor symptoms \& cognition & 176 & 2{,}300 & 13.1 \\
    Mitochondria \& oxidative stress & 113 & 1{,}471 & 13.0 \\
    Stem cells \& gene therapy & 32 & 313 & 9.8 \\
    Deep brain stimulation \& surgery & 114 & 747 & 6.6 \\
    Genetics (LRRK2/GBA/PINK1/PRKN) & 282 & 1{,}785 & 6.3 \\
    Pharmacotherapy \& levodopa & 303 & 759 & 2.5 \\
    \bottomrule
  \end{tabular}
\end{table}

\begin{table}[t]
  \centering
  \small
  \caption{Sub-fields tracked by the analytics workspace.}
  \label{tab:topics}
  \begin{tabularx}{\linewidth}{@{}XX@{}}
    \toprule
    AI, machine learning \& neuroimaging & Mitochondria \& oxidative stress \\
    Alpha-synuclein \& Lewy pathology & Myelination \& white matter \\
    Biomarkers \& diagnostics & Neuroinflammation \& glia \\
    Deep brain stimulation \& surgery & Non-motor symptoms \& cognition \\
    Genetics (LRRK2/GBA/PINK1/PRKN) & Pharmacotherapy \& levodopa \\
    Gut--brain axis \& microbiome & Stem cells \& gene therapy \\
    \bottomrule
  \end{tabularx}
\end{table}

\section{Implementation and deployment}\label{sec:impl}

\begin{figure}[t]
  \centering
  \begin{subfigure}[t]{0.49\linewidth}\includegraphics[width=\linewidth]{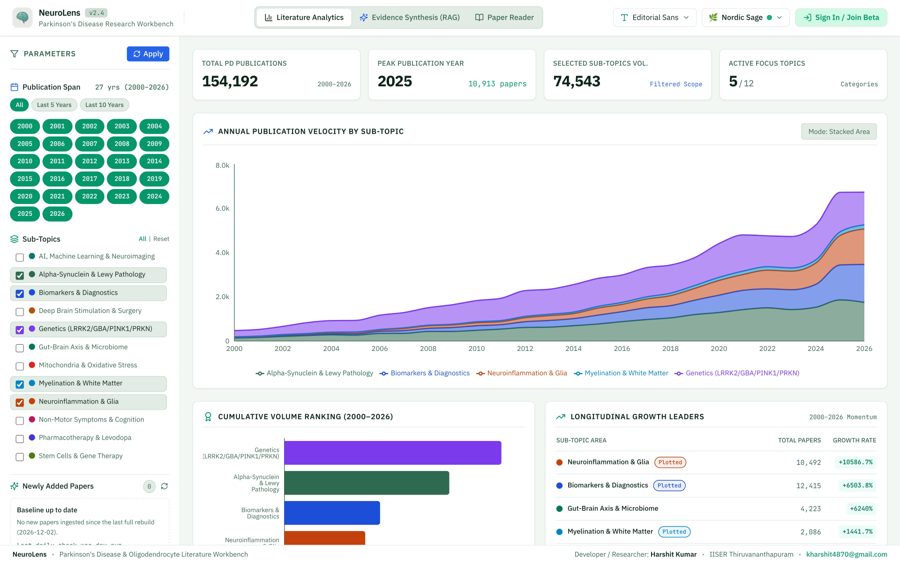}\caption{Nordic Sage (default).}\end{subfigure}\hfill
  \begin{subfigure}[t]{0.49\linewidth}\includegraphics[width=\linewidth]{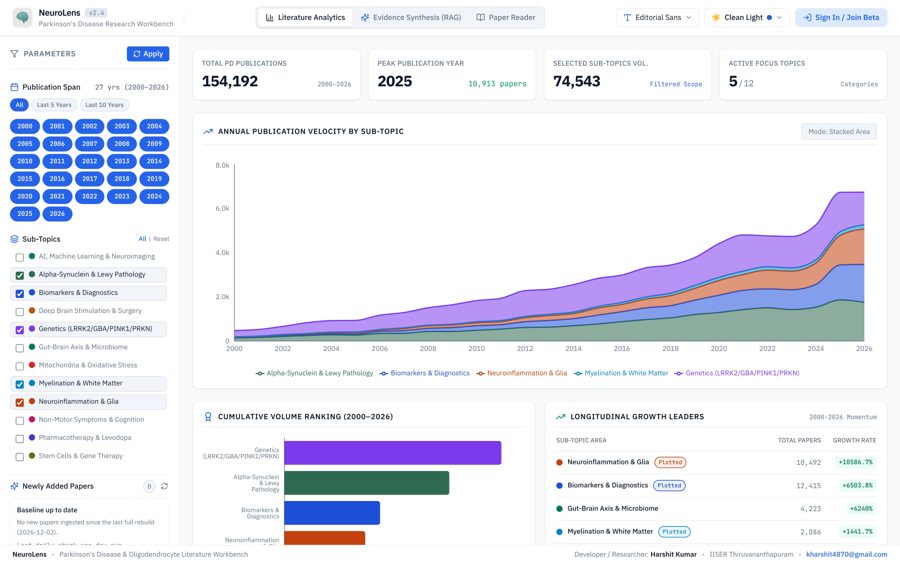}\caption{Clean Light.}\end{subfigure}\\[4pt]
  \begin{subfigure}[t]{0.49\linewidth}\includegraphics[width=\linewidth]{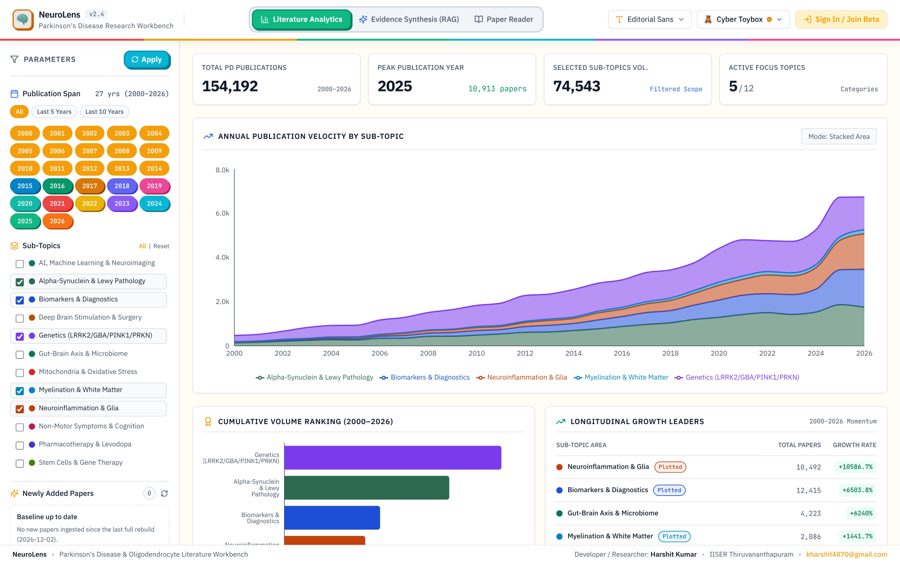}\caption{Cyber Toybox.}\end{subfigure}\hfill
  \begin{subfigure}[t]{0.49\linewidth}\includegraphics[width=\linewidth]{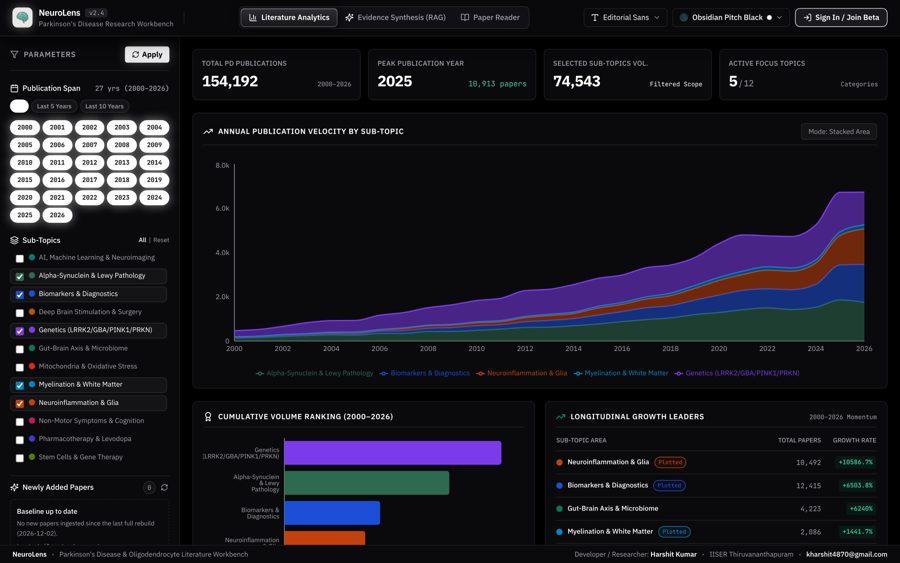}\caption{Obsidian Pitch Black.}\end{subfigure}
  \caption{The Analytics workspace in four of the available colour themes.}
  \label{fig:themes}
\end{figure}

The backend is written in Python~3.11 with FastAPI and Pydantic. Embeddings use Sentence-Transformers \cite{reimers2019sbert}, sparse retrieval uses \texttt{rank-bm25}, reranking uses FastEmbed with ONNX Runtime, and PDFs are processed with PyMuPDF. The frontend is a React and TypeScript single-page application (Vite, Tailwind CSS, Recharts, pdf.js). User accounts are optional: guests can use every feature. Accounts are stored in SQLite with scrypt-hashed passwords and signed session tokens, and activity logs are kept for seven days with masked IP addresses. The interface offers several colour themes and typefaces, which apply across all three workspaces (Figure~\ref{fig:themes}).

The system runs as four Docker containers (Qdrant, backend, Nginx-served frontend, and Caddy for automatic HTTPS) on a single cloud virtual machine with no GPU. The production stack runs on CPU only: the 33M-parameter embedding model and the ONNX MiniLM cross-encoder run on CPU, and generation is delegated to a hosted LLM API. Each component is wrapped so that a failure disables only the dependent feature (for example, chat returns HTTP~503 while analytics and the reader keep working). The Qdrant collection holds 32{,}059 vectors (384 dimensions, cosine distance, HNSW with $m=16$ and \texttt{ef\_construct}$=100$). Table~\ref{tab:versions} lists the main library versions used for the evaluation, and the repository's unit tests (6) pass.

\begin{table}[t]
  \centering
  \small
  \caption{Main software components and versions in the evaluated backend image.}
  \label{tab:versions}
  \begin{tabular}{@{}ll@{\hspace{2em}}ll@{}}
    \toprule
    FastAPI & 0.165.2 & ONNX Runtime & 1.32.0 \\
    Pydantic & 2.14.4 & FastEmbed & 0.9.1 \\
    qdrant-client & 1.20.0 & rank-bm25 & 0.2.2 \\
    Sentence-Transformers & 6.3.0 & Groq SDK & 1.7.0 \\
    \bottomrule
  \end{tabular}
\end{table}

\section{Evaluation}\label{sec:eval}

\subsection{Evaluation harness}

An offline harness runs a question set either against the live API or in-process and records, per question: stage latencies (retrieval, reranking, generation, total); \emph{citation grounding precision}, the fraction of bracketed citations in the answer that refer to an actually retrieved passage,
\begin{equation}
\text{grounding precision}=\frac{\#\{\text{citations } [n] \text{ with } 1\le n\le N_{\text{retrieved}}\}}{\#\{\text{citations}\}};
\end{equation}
\emph{concept coverage}, the fraction of expected key concepts present in the answer; optional retrieval recall against gold PMIDs; and an optional LLM-as-judge faithfulness score \cite{zheng2023judge}.

\subsection{Preliminary results}

Table~\ref{tab:eval} reports a preliminary run on three expert-style questions covering glial biology, fluid biomarkers and genetics. Every citation in all three answers referred to a retrieved passage (grounding precision 1.0), the answers covered 75--80\% of the expected concepts, and hybrid retrieval took about 0.3\,s. In this run, reranking dominated latency (18--23\,s), which motivated the present configuration: an ONNX cross-encoder scoring only 15 candidates of 400 characters each, under a 2-second timeout with a heuristic fallback.

\begin{table}[t]
  \centering
  \small
  \caption{Preliminary evaluation (run of 29 November 2026; 10 retrieved chunks per answer). Latencies in milliseconds.}
  \label{tab:eval}
  \begin{tabularx}{\linewidth}{@{}lXrrrcc@{}}
    \toprule
    \textbf{ID} & \textbf{Question (abridged)} & \textbf{Retr.} & \textbf{Rerank} & \textbf{Gen.} & \textbf{Ground.} & \textbf{Concepts} \\
    \midrule
    Q1 & $\alpha$-synuclein in oligodendrocytes $\rightarrow$ demyelination & 341 & 17{,}954 & 24{,}232 & 1.00 & 0.75 \\
    Q2 & CSF protein markers separating PD from MSA & 366 & 23{,}241 & 3{,}388 & 1.00 & 0.75 \\
    Q3 & GBA1 $\rightarrow$ impaired autophagy $\rightarrow$ $\alpha$-synuclein aggregation & 311 & 23{,}031 & 3{,}548 & 1.00 & 0.80 \\
    \bottomrule
  \end{tabularx}
\end{table}

\begin{figure}[t]
  \centering
  \includegraphics[width=\linewidth]{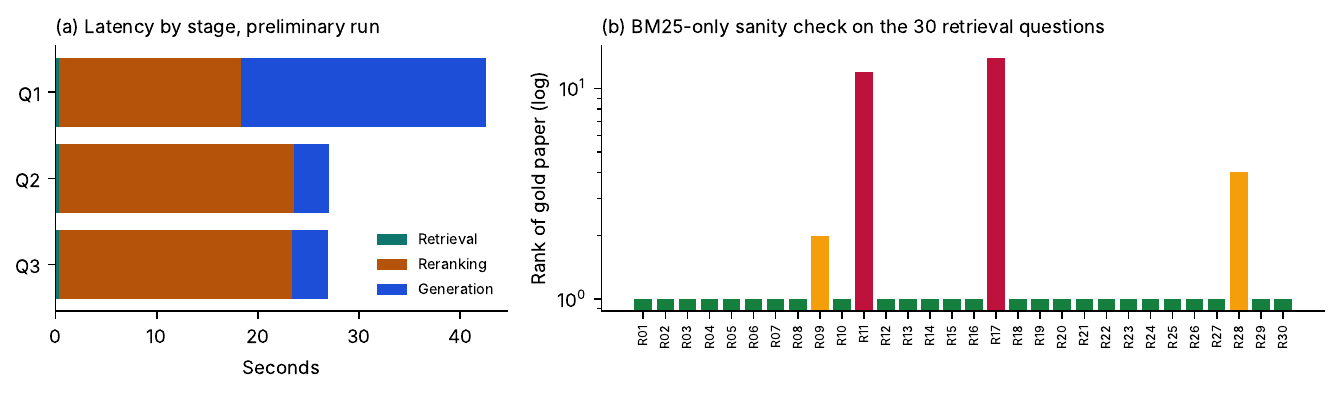}
  \caption{(a) Per-stage latency in the preliminary run (Table~\ref{tab:eval}); reranking dominated before the switch to the ONNX cross-encoder with a 2-second budget. (b) Rank of the gold paper when only the BM25 component is used, for the 30 retrieval questions (green: rank 1; amber: ranks 2--10; red: below 10).}
  \label{fig:prelim}
\end{figure}

Grounding precision as defined here verifies that citations point to real retrieved evidence; it does \emph{not} verify that each cited passage actually supports its sentence. Three questions are also far too few to support general claims. These results should therefore be read as a functional check, not as a measure of answer quality.

\subsection{Retrieval benchmark}\label{sec:retr}

\paragraph{Benchmark.} The main benchmark has 30 questions in four categories (Appendix~\ref{app:bench}, Table~\ref{tab:benchB}): 8 \emph{factual-mechanism} questions (e.g.\ RT-QuIC seed amplification, PINK1--Parkin mitophagy), 8 \emph{multi-hop} questions that link several cell types or mechanisms (e.g.\ iron dysregulation and ferroptosis in oligodendrocytes), 7 \emph{comparison} questions that contrast two entities (e.g.\ GBA1 versus LRRK2, body-first versus brain-first propagation), and 7 \emph{unanswerable} questions. The unanswerable ones either name fabricated assays and drugs (ZQ-412, CRBN-880, NeuroVex-709, QX-19) or lie outside the domain (breast-cancer drugs, semiconductor manufacturing). Each answerable question lists one to three expected papers (47 PMIDs in total, all present in the index) and a set of expected key terms. The expected papers were assigned when the benchmark was written and have not yet been verified independently by domain experts.

\paragraph{Setup.} All runs used the production backend Docker image, models and index (32{,}059 vectors), executed on a laptop CPU (Intel Core i5-12450H, 16\,GB RAM) without a GPU and without any LLM calls. We compare three configurations: \emph{BM25 only}; \emph{dense only} (top 15 \texttt{bge-small} neighbours from Qdrant, no reranking); and the production pipeline, \emph{hybrid + rerank} (dense and BM25 fused by RRF, then the ONNX cross-encoder). Scoring is strict and at the paper level: retrieved chunks are de-duplicated by PMID in rank order, and a question counts as solved at rank $r$ when the first expected PMID appears at rank $r$. We report Hit@1, Hit@3 and MRR over the 23 answerable questions. The evaluation harness logged the top five chunks for the dense and hybrid configurations and the top 50 papers for BM25, so MRR for BM25 also credits ranks beyond five, which slightly favours BM25.

\begin{figure}[t]
  \centering
  \includegraphics[width=\linewidth]{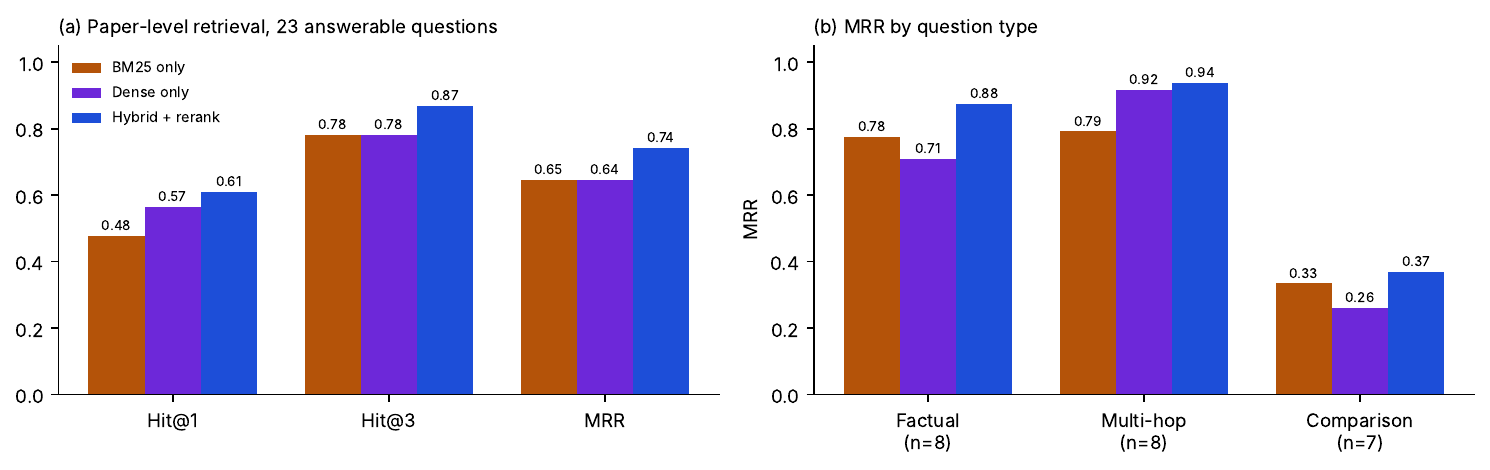}
  \caption{Retrieval on the categorised benchmark: (a) Hit@1, Hit@3 and MRR for the three configurations; (b) MRR by question type.}
  \label{fig:retr}
\end{figure}

\paragraph{Results.} Table~\ref{tab:retr} and Figure~\ref{fig:retr} show that the production pipeline outperforms each retriever alone. It ranks an expected paper first for 14 of 23 questions (61\%, versus 57\% for dense and 48\% for BM25) and within the top three for 20 of 23 (87\%, versus 78\% for both single retrievers), raising MRR from 0.65 to 0.74. The two single retrievers succeed on partly different questions: dense search ranked an expected paper first for four questions where BM25 did not, and BM25 did so for two questions where dense search did not. Fusion and reranking combine these strengths. By category, multi-hop (MRR 0.94) and factual questions (0.88) are handled well, but comparison questions are markedly harder for every configuration (0.26--0.37). A question about two entities tends to retrieve passages that discuss one of them in depth rather than papers that compare both.

\begin{table}[t]
  \centering
  \small
  \caption{Paper-level retrieval on the 23 answerable questions of the categorised benchmark (strict scoring against expected PMIDs). Best values in bold.}
  \label{tab:retr}
  \resizebox{\linewidth}{!}{\begin{tabular}{@{}lccc@{\hspace{1.5em}}ccc@{}}
    \toprule
    & & & & \multicolumn{3}{c}{\textbf{MRR by question type}} \\
    \cmidrule(l){5-7}
    \textbf{Configuration} & \textbf{Hit@1} & \textbf{Hit@3} & \textbf{MRR} & Factual (8) & Multi-hop (8) & Comparison (7) \\
    \midrule
    BM25 only & 0.48 & 0.78 & 0.65 & 0.78 & 0.79 & 0.34 \\
    Dense only & 0.57 & 0.78 & 0.65 & 0.71 & 0.92 & 0.26 \\
    Hybrid + rerank (production) & \textbf{0.61} & \textbf{0.87} & \textbf{0.74} & \textbf{0.88} & \textbf{0.94} & \textbf{0.37} \\
    \bottomrule
  \end{tabular}}
\end{table}

\paragraph{Latency.} Table~\ref{tab:lat} gives per-stage latency for the 30 benchmark questions. On the laptop, hybrid retrieval (query embedding, dense search, BM25 and fusion) had a median of 248\,ms and cross-encoder reranking of 15 candidates a median of 286\,ms, so a full retrieval took about half a second before generation. On the production server, the backend log recorded reranking times of 0.55--1.24\,s for seven consecutive live requests, well within the 2-second budget. In the earlier preliminary run reranking took 18--23\,s (Table~\ref{tab:eval}).

\begin{table}[t]
  \centering
  \small
  \caption{Per-stage latency (ms) for the 30 benchmark questions on the evaluation laptop (median / 95th percentile).}
  \label{tab:lat}
  \begin{tabular}{@{}lrrrr@{}}
    \toprule
    \textbf{Configuration} & \textbf{Retrieve} & \textbf{Rerank} & \textbf{Guardrail} & \textbf{Total} \\
    \midrule
    Dense only & 69 / 155 & -- & -- & 70 / 155 \\
    Hybrid + rerank & 248 / 287 & 286 / 335 & -- & 532 / 609 \\
    Hybrid + rerank + guardrail & 239 / 277 & 339 / 365 & 2.0 / 2.7 & 574 / 632 \\
    \bottomrule
  \end{tabular}
\end{table}

\paragraph{Known-item set.} We also wrote a second set of 30 questions, each from one specific paper in the index (Table~\ref{tab:benchA}). Questions written from a known paper share much of its vocabulary, and BM25 alone already placed the source paper first for 26 of the 30 (Figure~\ref{fig:prelim}b). This set therefore mainly confirms that the pipeline can find a specific known paper, and is not used to compare configurations.

\subsection{Abstention guardrail}\label{sec:guard}

We ran the same 30 questions through the production pipeline with the guardrail gate off and on. Without it, none of the seven unanswerable questions is stopped before generation. The final behaviour then depends on the LLM following its instruction to say when the excerpts do not cover a question; this is part of the end-to-end evaluation below. With the gate on, all seven unanswerable questions were declined before any LLM call. One of the 23 answerable questions was wrongly declined: the comparison of body-first and brain-first propagation, whose salient-term overlap with the retrieved passages (0.29) fell below the 0.48 threshold. Abstention accuracy was therefore 29 of 30 (97\%), compared with 23 of 30 (77\%) when unanswerable questions are not intercepted. The gate added about 2\,ms per question (Table~\ref{tab:guard}). Because the gate saves an LLM call for every declined question, it also reduces cost.

\begin{table}[t]
  \centering
  \small
  \caption{Effect of the abstention gate on the 30-question benchmark (decision before any LLM call).}
  \label{tab:guard}
  \begin{tabular}{@{}lcc@{}}
    \toprule
    & \textbf{Gate off} & \textbf{Gate on} \\
    \midrule
    Unanswerable questions declined (of 7) & 0 & \textbf{7} \\
    Answerable questions wrongly declined (of 23) & 0 & 1 \\
    Abstention accuracy (of 30) & 0.77 & \textbf{0.97} \\
    Added latency (median) & -- & 2.0\,ms \\
    \bottomrule
  \end{tabular}
\end{table}

\subsection{End-to-end answer evaluation (in progress)}

The final stage of the evaluation sends 25 questions to the public deployment: six from each answerable category and all seven unanswerable ones. For each answer we will assess (i) \emph{citation validity}, whether every bracketed citation refers to a retrieved passage; (ii) \emph{citation support}, whether each cited sentence is fully, partially or not supported by its passage, following \cite{liu2023verifiability,gao2023alce}; (iii) whether the answer cites an expected paper; (iv) whether unanswerable questions are declined by the LLM itself, with the guardrail off as in the default deployment; (v) coverage of the expected key terms; and (vi) end-to-end latency. These results will be reported in the next version of this preprint.

\subsection{Further evaluation}

Beyond the benchmark, a fuller evaluation will add: expert ratings by PD researchers of correctness, completeness and usefulness; comparison with the same LLM without retrieval, with PubMed keyword search and with a general-purpose research assistant; a measurement of freshness (delay between a paper's appearance in PubMed and its availability in \nl{}); and a task-based usability study comparing the time researchers need to locate supporting evidence with and without \nl{}.

\section{Limitations and responsible use}\label{sec:limits}

\begin{itemize}
  \item \textbf{Coverage bias.} Full-text answers draw only on the open-access subset of PMC, and the seed corpus emphasises five topics. Important findings published behind paywalls or in other areas may be missing.
  \item \textbf{Residual errors.} Grounding reduces but does not eliminate errors: the LLM may still misstate or over-generalise a passage, or combine passages incorrectly. The interface is designed so that every claim can be checked against its source, and users should do so.
  \item \textbf{Retrieval limits.} Fixed-size chunks can split an argument across passages, and a small general-domain embedding model may miss specialised phrasing. Comparison questions are retrieved markedly worse than factual or multi-hop ones (Section~\ref{sec:retr}).
  \item \textbf{Evaluation scope.} The benchmarks are small (30 questions each), their expected papers have not yet been verified by independent experts, and the end-to-end answer evaluation is still in progress. The guardrail's thresholds have not yet been validated on questions outside this benchmark, so its error rates may be optimistic.
  \item \textbf{Dependence on hosted LLMs.} Answers may vary with the provider and model version available at the time of the query.
  \item \textbf{Not for clinical use.} \nl{} is a research tool. It is not designed or validated to support diagnosis or treatment decisions.
  \item \textbf{Privacy.} Optional accounts store minimal data; activity logs are kept for seven days with masked IP addresses, and the service can be used without an account.
\end{itemize}

\section{Availability}\label{sec:avail}

\nl{} is freely accessible at \url{https://neurolens.duckdns.org/} and can be used without registration (``Continue as Guest''). A three-minute video walkthrough is available at \url{https://www.youtube.com/watch?v=CgMcEb2twPk}. The source code is available from the authors upon reasonable request.

\section{Conclusion}

\nl{} shows that an evidence-grounded literature assistant for a single disease area can be built from established retrieval components, run on modest CPU-only infrastructure, and keep itself current. Its distinguishing design choice is to treat every generated claim as a pointer into the literature: a citation leads to the exact passage, and the passage leads to the paper. Future work will complete the evaluation protocol above, extend full-text coverage beyond the seed topics, add PD-specific embedding and reranking models, and generalise the pipeline to other neurodegenerative diseases.

\bibliographystyle{unsrtnat}
\bibliography{refs}

@inproceedings{lewis2020rag,
  title     = {Retrieval-Augmented Generation for Knowledge-Intensive {NLP} Tasks},
  author    = {Lewis, Patrick and Perez, Ethan and Piktus, Aleksandra and Petroni, Fabio and Karpukhin, Vladimir and Goyal, Naman and K{\"u}ttler, Heinrich and Lewis, Mike and Yih, Wen-tau and Rockt{\"a}schel, Tim and Riedel, Sebastian and Kiela, Douwe},
  booktitle = {Advances in Neural Information Processing Systems},
  volume    = {33},
  pages     = {9459--9474},
  year      = {2020}
}

@inproceedings{cormack2009rrf,
  title     = {Reciprocal Rank Fusion Outperforms {Condorcet} and Individual Rank Learning Methods},
  author    = {Cormack, Gordon V. and Clarke, Charles L. A. and B{\"u}ttcher, Stefan},
  booktitle = {Proceedings of the 32nd International ACM SIGIR Conference on Research and Development in Information Retrieval},
  pages     = {758--759},
  year      = {2009}
}

@article{robertson2009bm25,
  title   = {The Probabilistic Relevance Framework: {BM25} and Beyond},
  author  = {Robertson, Stephen and Zaragoza, Hugo},
  journal = {Foundations and Trends in Information Retrieval},
  volume  = {3},
  number  = {4},
  pages   = {333--389},
  year    = {2009}
}

@inproceedings{karpukhin2020dpr,
  title     = {Dense Passage Retrieval for Open-Domain Question Answering},
  author    = {Karpukhin, Vladimir and O{\u{g}}uz, Barlas and Min, Sewon and Lewis, Patrick and Wu, Ledell and Edunov, Sergey and Chen, Danqi and Yih, Wen-tau},
  booktitle = {Proceedings of the 2020 Conference on Empirical Methods in Natural Language Processing (EMNLP)},
  pages     = {6769--6781},
  year      = {2020}
}

@article{nogueira2019passage,
  title   = {Passage Re-ranking with {BERT}},
  author  = {Nogueira, Rodrigo and Cho, Kyunghyun},
  journal = {arXiv preprint arXiv:1901.04085},
  year    = {2019}
}

@inproceedings{reimers2019sbert,
  title     = {Sentence-{BERT}: Sentence Embeddings using {Siamese} {BERT}-Networks},
  author    = {Reimers, Nils and Gurevych, Iryna},
  booktitle = {Proceedings of the 2019 Conference on Empirical Methods in Natural Language Processing and the 9th International Joint Conference on Natural Language Processing (EMNLP-IJCNLP)},
  pages     = {3982--3992},
  year      = {2019}
}

@article{xiao2023bge,
  title   = {{C-Pack}: Packaged Resources To Advance General {Chinese} Embedding},
  author  = {Xiao, Shitao and Liu, Zheng and Zhang, Peitian and Muennighoff, Niklas},
  journal = {arXiv preprint arXiv:2309.07597},
  year    = {2023}
}

@inproceedings{wang2020minilm,
  title     = {{MiniLM}: Deep Self-Attention Distillation for Task-Agnostic Compression of Pre-Trained Transformers},
  author    = {Wang, Wenhui and Wei, Furu and Dong, Li and Bao, Hangbo and Yang, Nan and Zhou, Ming},
  booktitle = {Advances in Neural Information Processing Systems},
  volume    = {33},
  pages     = {5776--5788},
  year      = {2020}
}

@article{bajaj2016msmarco,
  title   = {{MS MARCO}: A Human Generated {MAchine} Reading {COmprehension} Dataset},
  author  = {Bajaj, Payal and Campos, Daniel and Craswell, Nick and Deng, Li and Gao, Jianfeng and Liu, Xiaodong and Majumder, Rangan and McNamara, Andrew and Mitra, Bhaskar and Nguyen, Tri and Rosenberg, Mir and Song, Xia and Stoica, Alina and Tiwary, Saurabh and Wang, Tong},
  journal = {arXiv preprint arXiv:1611.09268},
  year    = {2016}
}

@article{jin2023medcpt,
  title   = {{MedCPT}: Contrastive Pre-trained Transformers with Large-scale {PubMed} Search Logs for Zero-shot Biomedical Information Retrieval},
  author  = {Jin, Qiao and Kim, Won and Chen, Qingyu and Comeau, Donald C. and Yeganova, Lana and Wilbur, W. John and Lu, Zhiyong},
  journal = {Bioinformatics},
  volume  = {39},
  number  = {11},
  pages   = {btad651},
  year    = {2023}
}

@article{ji2023hallucination,
  title   = {Survey of Hallucination in Natural Language Generation},
  author  = {Ji, Ziwei and Lee, Nayeon and Frieske, Rita and Yu, Tiezheng and Su, Dan and Xu, Yan and Ishii, Etsuko and Bang, Ye Jin and Madotto, Andrea and Fung, Pascale},
  journal = {ACM Computing Surveys},
  volume  = {55},
  number  = {12},
  pages   = {1--38},
  year    = {2023}
}

@article{lala2023paperqa,
  title   = {{PaperQA}: Retrieval-Augmented Generative Agent for Scientific Research},
  author  = {L{\'a}la, Jakub and O'Donoghue, Odhran and Shtedritski, Aleksandar and Cox, Sam and Rodriques, Samuel G. and White, Andrew D.},
  journal = {arXiv preprint arXiv:2312.07559},
  year    = {2023}
}

@article{tsatsaronis2015bioasq,
  title   = {An Overview of the {BIOASQ} Large-Scale Biomedical Semantic Indexing and Question Answering Competition},
  author  = {Tsatsaronis, George and Balikas, Georgios and Malakasiotis, Prodromos and Partalas, Ioannis and Zschunke, Matthias and Alvers, Michael R. and Weissenborn, Dirk and Krithara, Anastasia and Petridis, Sergios and Polychronopoulos, Dimitris and others},
  journal = {BMC Bioinformatics},
  volume  = {16},
  pages   = {138},
  year    = {2015}
}

@article{malkov2018hnsw,
  title   = {Efficient and Robust Approximate Nearest Neighbor Search Using Hierarchical Navigable Small World Graphs},
  author  = {Malkov, Yu A. and Yashunin, Dmitry A.},
  journal = {IEEE Transactions on Pattern Analysis and Machine Intelligence},
  volume  = {42},
  number  = {4},
  pages   = {824--836},
  year    = {2018}
}

@inproceedings{es2024ragas,
  title     = {{RAGAs}: Automated Evaluation of Retrieval Augmented Generation},
  author    = {Es, Shahul and James, Jithin and Espinosa-Anke, Luis and Schockaert, Steven},
  booktitle = {Proceedings of the 18th Conference of the European Chapter of the Association for Computational Linguistics: System Demonstrations},
  pages     = {150--158},
  year      = {2024}
}

@inproceedings{zheng2023judge,
  title     = {Judging {LLM}-as-a-Judge with {MT-Bench} and {Chatbot Arena}},
  author    = {Zheng, Lianmin and Chiang, Wei-Lin and Sheng, Ying and Zhuang, Siyuan and Wu, Zhanghao and Zhuang, Yonghao and Lin, Zi and Li, Zhuohan and Li, Dacheng and Xing, Eric P. and Zhang, Hao and Gonzalez, Joseph E. and Stoica, Ion},
  booktitle = {Advances in Neural Information Processing Systems},
  volume    = {36},
  year      = {2023}
}

@inproceedings{xiong2024medrag,
  title     = {Benchmarking Retrieval-Augmented Generation for Medicine},
  author    = {Xiong, Guangzhi and Jin, Qiao and Lu, Zhiyong and Zhang, Aidong},
  booktitle = {Findings of the Association for Computational Linguistics: ACL 2024},
  pages     = {6233--6251},
  year      = {2024}
}

@inproceedings{gao2023alce,
  title     = {Enabling Large Language Models to Generate Text with Citations},
  author    = {Gao, Tianyu and Yen, Howard and Yu, Jiatong and Chen, Danqi},
  booktitle = {Proceedings of the 2023 Conference on Empirical Methods in Natural Language Processing},
  pages     = {6465--6488},
  year      = {2023}
}

@inproceedings{liu2023verifiability,
  title     = {Evaluating Verifiability in Generative Search Engines},
  author    = {Liu, Nelson F. and Zhang, Tianyi and Liang, Percy},
  booktitle = {Findings of the Association for Computational Linguistics: EMNLP 2023},
  pages     = {7001--7025},
  year      = {2023}
}

@article{lu2011pubmed,
  title   = {{PubMed} and Beyond: A Survey of Web Tools for Searching Biomedical Literature},
  author  = {Lu, Zhiyong},
  journal = {Database},
  volume  = {2011},
  pages   = {baq036},
  year    = {2011}
}

@article{bornmann2015growth,
  title   = {Growth Rates of Modern Science: A Bibliometric Analysis Based on the Number of Publications and Cited References},
  author  = {Bornmann, Lutz and Mutz, R{\"u}diger},
  journal = {Journal of the Association for Information Science and Technology},
  volume  = {66},
  number  = {11},
  pages   = {2215--2222},
  year    = {2015}
}

@article{bloem2021pd,
  title   = {Parkinson's Disease},
  author  = {Bloem, Bastiaan R. and Okun, Michael S. and Klein, Christine},
  journal = {The Lancet},
  volume  = {397},
  number  = {10291},
  pages   = {2284--2303},
  year    = {2021}
}

@article{gbd2018pd,
  title   = {Global, Regional, and National Burden of {Parkinson's} Disease, 1990--2016: A Systematic Analysis for the {Global Burden of Disease Study} 2016},
  author  = {{GBD 2016 Parkinson's Disease Collaborators}},
  journal = {The Lancet Neurology},
  volume  = {17},
  number  = {11},
  pages   = {939--953},
  year    = {2018}
}

@article{grattafiori2024llama3,
  title   = {The {Llama} 3 Herd of Models},
  author  = {Grattafiori, Aaron and others},
  journal = {arXiv preprint arXiv:2407.21783},
  year    = {2024}
}

@misc{grobid,
  title        = {{GROBID}: A Machine Learning Software for Extracting Information from Scholarly Documents},
  author       = {{GROBID contributors}},
  howpublished = {\url{https://github.com/kermitt2/grobid}},
  year         = {2008--2026}
}

@misc{qdrant,
  title        = {Qdrant: Vector Similarity Search Engine and Vector Database},
  author       = {{Qdrant contributors}},
  howpublished = {\url{https://github.com/qdrant/qdrant}},
  year         = {2021--2026}
}

\appendix
\section{Benchmark questions}\label{app:bench}

\begin{small}
\begin{longtable}{@{}lp{7.6cm}lp{2.3cm}c@{}}
\caption{Categorised benchmark used in Sections~\ref{sec:retr}--\ref{sec:guard}. Expected = expected PMIDs. E2E = included in the 25-question end-to-end evaluation.}\label{tab:benchB}\\
\toprule
\textbf{ID} & \textbf{Question} & \textbf{Type} & \textbf{Expected} & \textbf{E2E} \\
\midrule
\endfirsthead
\toprule
\textbf{ID} & \textbf{Question} & \textbf{Type} & \textbf{Expected} & \textbf{E2E} \\
\midrule
\endhead
B01 & How does alpha-synuclein misfolding and RT-QuIC seed amplification detect synucleinopathy in cerebrospinal fluid? & Factual & 34894214, 41827884, 34984585 & \checkmark \\
B02 & How do oligodendrocyte myelin deficits and oligodendrocyte-astrocyte crosstalk contribute to Parkinson's disease progression? & Multi-hop & 40410211, 39777410, 32727582 & \checkmark \\
B03 & Compare GBA1 glucocerebrosidase dysfunction with LRRK2 kinase mutations in glial and neuronal Parkinson's pathology. & Comparison & 38454456, 39062584, 39138468 & \checkmark \\
B04 & How does PINK1 and Parkin mitophagy impairment affect ensheathing glia and mitochondrial homeostasis in Parkinson's disease? & Factual & 42592915, 40581642, 35394697 & \checkmark \\
B05 & Does the ZQ-412 urinary peptide assay predict levodopa-induced dyskinesia within 48 hours of dosing? & Unanswerable & -- & \checkmark \\
B06 & What role does DNA methylation play in regulating oligodendroglia function and dysfunction in neurodegeneration? & Factual & 37386505 & \checkmark \\
B07 & How does LRRK2 regulate oligodendrocyte precursor cell differentiation and maturation? & Factual & 39062584, 39138468 & \checkmark \\
B08 & What mechanisms link GBA1 inactivation in oligodendrocytes to myelination defects and alpha-synuclein pathology? & Factual & 38454456 & \checkmark \\
B09 & How do BCAS1-positive immature oligodendrocytes respond to alpha-synuclein pathology in human synucleinopathies? & Factual & 32727582 &  \\
B10 & How do extracellular vesicles mediate cell-to-cell transmission and serve as diagnostic biomarkers in Parkinson's disease? & Factual & 37621405, 41594697, 34196429 & \checkmark \\
B11 & What role does NLRP3 inflammasome activation in microglia play in neuroinflammation and dopaminergic neuron loss? & Factual & 41594697 &  \\
B12 & How does iron dysregulation and ferroptosis injure oligodendrocytes in Parkinson's disease? & Multi-hop & 42793329, 40410211 & \checkmark \\
B13 & How do single-nucleus transcriptomics studies implicate oligodendrocytes alongside microglia as active drivers rather than bystanders in PD? & Multi-hop & 39777410, 39138468, 42166149 & \checkmark \\
B14 & How do microglia, astrocytes, and oligodendrocytes interact in a coordinated neuroinflammatory cascade during Parkinson's disease? & Multi-hop & 41594697, 40410211 & \checkmark \\
B15 & How does peripheral immune activation and oligomeric alpha-synuclein signaling link gut or systemic inflammation to CNS neurodegeneration? & Multi-hop & 38985290, 41981587 & \checkmark \\
B16 & How do mitochondrial dynamics, VAPB-mediated vesicular transport, and endolysosomal defects converge on alpha-synuclein aggregation? & Multi-hop & 34196429, 41935042, 28883016 &  \\
B17 & How are disrupted cortical myelination networks linked to cognitive impairment and non-motor progression in Parkinson's disease? & Multi-hop & 35394697, 31354934 & \checkmark \\
B18 & How do TAM receptor pathways bridge neuroinflammation and remyelination failure in demyelinating and neurodegenerative conditions? & Multi-hop & 31636733 &  \\
B19 & How do stem cell-based dopamine replacement and gene-targeted biomarker strategies differ in therapeutic mechanism and clinical readiness? & Comparison & 33137927, 32560161 &  \\
B20 & Distinguish oligodendroglial cytoplasmic inclusions in MSA from neuronal Lewy bodies in Parkinson's disease and DLB. & Comparison & 41827884, 32727582 & \checkmark \\
B21 & Compare body-first versus brain-first alpha-synuclein propagation models in prodromal Parkinson's disease. & Comparison & 38985290, 41827884 & \checkmark \\
B22 & Contrast reactive astrocytic support versus phagocytic microglial activation in alpha-synuclein clearance and neurotoxicity. & Comparison & 41594697, 40410211 & \checkmark \\
B23 & Compare CSF alpha-synuclein seed amplification assays (SAA/RT-QuIC) with neurofilament light chain (NfL) for differential PD diagnosis. & Comparison & 34894214, 41827884 & \checkmark \\
B24 & Contrast subthalamic nucleus (STN) and globus pallidus internus (GPi) neurostimulation or focused ultrasound targets in PD. & Comparison & 35550514 & \checkmark \\
B25 & What Phase III remission rates were reported for CRBN-880 in vivo base editing in juvenile Parkinson's cohorts? & Unanswerable & -- & \checkmark \\
B26 & How does Martian regolith microgravity accelerate oligodendrocyte MBP demyelination in Parkinson's astronauts? & Unanswerable & -- & \checkmark \\
B27 & Which HER2-targeted antibody-drug conjugate achieved the highest overall survival in stage IV pancreatic ductal carcinoma? & Unanswerable & -- & \checkmark \\
B28 & What is the FDA-approved pediatric dosing schedule for NeuroVex-709 acoustic vagus implants in refractory epilepsy? & Unanswerable & -- & \checkmark \\
B29 & How does the hypothetical QX-19 prionoid chaperone disassemble retinal photoreceptor complexes in avian species? & Unanswerable & -- & \checkmark \\
B30 & What were the quarterly semiconductor EUV lithography wafer yield percentages reported for 2nm nodes in 2025? & Unanswerable & -- & \checkmark \\
\bottomrule
\end{longtable}

\begin{longtable}{@{}lp{11cm}r@{}}
\caption{Known-item set. Gold = PMID of the paper each question was written from.}\label{tab:benchA}\\
\toprule
\textbf{ID} & \textbf{Question} & \textbf{Gold PMID} \\
\midrule
\endfirsthead
\toprule
\textbf{ID} & \textbf{Question} & \textbf{Gold PMID} \\
\midrule
\endhead
R01 & Which screening approaches have been combined to discover small molecules that block alpha-synuclein aggregation? & 35013421 \\
R02 & How does alpha-synuclein interfere with the ESCRT machinery, and can blocking this interaction protect dopaminergic neurons? & 37076542 \\
R03 & Can an olive-derived polyphenol reduce alpha-synuclein aggregation and toxicity in Parkinson's models? & 40702289 \\
R04 & Is reduced methylation of SNCA intron 1 associated with higher alpha-synuclein levels in Parkinson's post-mortem brain? & 28173842 \\
R05 & Do endogenous alpha-synuclein expression levels determine how efficiently seeded aggregation occurs in cells? & 34984585 \\
R06 & Is alpha-synuclein expressed in melanoma, and what might this mean for the link between melanoma and Parkinson's disease? & 20463956 \\
R07 & Can alpha-synuclein seeding activity be detected in duodenal biopsies from living Parkinson's patients? & 37390080 \\
R08 & Which body-fluid biomarkers help identify cognitive impairment in Parkinson's disease? & 42170620 \\
R09 & What pharmacodynamic biomarkers can show target engagement for LRRK2 kinase inhibitors in clinical trials? & 32903744 \\
R10 & How do protein aggregates and synaptic dysfunction compare between Parkinson's and Alzheimer's disease at the neuropathological and biomarker level? & 33325398 \\
R11 & What is the current status of cerebrospinal fluid biomarkers for diagnosing and monitoring Parkinson's disease? & 35204829 \\
R12 & What have proteomic studies of tissue, plasma, CSF and exosomes revealed about biomarkers shared by ALS and Parkinson's disease? & 36012563 \\
R13 & How does repetitive transcranial magnetic stimulation change brain connectivity in Parkinson's patients with freezing of gait? & 32699818 \\
R14 & How common is neurogenic orthostatic hypotension in Parkinson's disease, and how should it be screened and treated? & 31456212 \\
R15 & What microbiome-targeted therapies are being explored for Parkinson's disease? & 39568727 \\
R16 & Through which mechanisms might physical exercise improve motor and non-motor symptoms in Parkinson's disease? & 36617448 \\
R17 & What role does ferroptosis play in Parkinson's disease and how could it be targeted therapeutically? & 39833092 \\
R18 & Should deep brain stimulation be offered earlier in the course of Parkinson's disease? & 23483564 \\
R19 & Does myelin damage in skin nerve fibres differ between Parkinson's disease, DLB and MSA? & 42156405 \\
R20 & What cell-type-specific roles does m6A RNA modification play in neurodegenerative disease? & 41294873 \\
R21 & How is brain iron dyshomeostasis linked to Parkinson's disease and other neuropsychiatric disorders? & 42094831 \\
R22 & What are the protective and harmful roles of connexin 43 hemichannels in neurodegenerative disease? & 42076023 \\
R23 & Are median and ulnar neuropathies in Parkinson's disease related to symptom severity and asymmetry? & 27843673 \\
R24 & Which human cellular models are suitable for studying neurotoxicity of PFAS in Parkinson's and related diseases? & 41441202 \\
R25 & What are the functions of septins in neurons and glia, and how are they implicated in neurological disorders? & 41068831 \\
R26 & How do senescence signatures differ between human brain cell types, including oligodendrocytes and dopaminergic-like neurons? & 41381419 \\
R27 & Can neuronal, astrocytic and oligodendrocytic alpha-synuclein pathology be staged neuropathologically in Parkinson's disease? & 39934841 \\
R28 & What changes in oligodendrocyte subpopulations have single-nucleus transcriptomics revealed in Parkinson's disease? & 37710343 \\
R29 & How are disease-associated oligodendrocyte signatures dysregulated in spinocerebellar ataxia type 3? & 36875652 \\
R30 & Do cells of the oligodendrocyte lineage express alpha-synuclein themselves, and how does this change during maturation? & 26235891 \\
\bottomrule
\end{longtable}
\end{small}

\end{document}